\documentclass{article} % For LaTeX2e
\usepackage{iclr2027_conference,times}

\usepackage[utf8]{inputenc}
\usepackage[T1]{fontenc}
\usepackage{booktabs}
\usepackage{amsfonts}
\usepackage{amsmath}
\usepackage{amssymb}
\usepackage{microtype}
\usepackage{graphicx}
\usepackage{multirow,array}
\usepackage{capt-of}
\usepackage{enumitem}
\usepackage{xcolor}
\usepackage[pagebackref=false, breaklinks=true, colorlinks,
            citecolor=citecolor, linkcolor=linkcolor, urlcolor=citecolor,
            bookmarks=false]{hyperref}
\definecolor{citecolor}{HTML}{0071BC} % citation links
\definecolor{linkcolor}{HTML}{ED1C24} % internal links (refs, TOC, etc.)
\usepackage{url}

\newcommand{\phymem}{\textsc{PhyMem}}
\newcommand{\wanbase}{Wan2.1}
\newcommand{\wanours}{Wan2.1+\phymem{}}

\title{PhyMem: Retrieved Predictive Memories \\for Physically Plausible Video Generation}

\ifdefined\iflatexml
\author{Tianyi Li\textsuperscript{1}, Zhengyu Fang\textsuperscript{1}, Xiaoge Zhang\textsuperscript{1}, Kaiyu Tang\textsuperscript{1}, Huiyuan Chen\textsuperscript{1}, \\
 \textbf{Yuzhong Chen}\textsuperscript{2}, \textbf{Zhimeng Jiang}\textsuperscript{3}, \textbf{Yuanxi Li}\textsuperscript{1}, \textbf{Jing Li}\textsuperscript{1} \\[3pt]
 \textsuperscript{1}Case Western Reserve University\quad
 \textsuperscript{2}Independent Researcher\quad
 \textsuperscript{3}Texas A\&M University \\
 {\small\texttt{\{txl805,zxf177,xxz705,kxt439,hxc501\}@case.edu}} \\
 {\small\texttt{\{cyz001383,zhimengj0326\}@gmail.com}} \\
 {\small\texttt{\{yxl3732,jxl175\}@case.edu}}
}
\else
\author{Tianyi Li\textsuperscript{1}, Zhengyu Fang\textsuperscript{1}, Xiaoge Zhang\textsuperscript{1}, Kaiyu Tang\textsuperscript{1}, Huiyuan Chen\textsuperscript{1}, \\
 \textbf{Yuzhong Chen}\textsuperscript{2}, \textbf{Zhimeng Jiang}\textsuperscript{3}, \textbf{Yuanxi Li}\textsuperscript{1}, \textbf{Jing Li}\textsuperscript{1} \\[3pt]
 \textsuperscript{1}Case Western Reserve University\quad
 \textsuperscript{2}Independent Researcher\quad
 \textsuperscript{3}Texas A\&M University \\
 {\small\texttt{\{txl805,zxf177,xxz705,kxt439,hxc501,yxl3732,jxl175\}@case.edu}} \\
 {\small\texttt{\{cyz001383,zhimengj0326\}@gmail.com}}
}
\fi

\hypersetup{
  pdftitle={PhyMem: Retrieved Predictive Memories for Physically Plausible Video Generation},
  pdfauthor={Tianyi Li, Zhengyu Fang, Xiaoge Zhang, Kaiyu Tang, Huiyuan Chen, Yuzhong Chen, Zhimeng Jiang, Yuanxi Li, Jing Li},
  pdfsubject={Published as a conference paper at ICLR 2027}
}

\iclrfinalcopy % camera-ready: prints the "Published as a conference paper at ICLR 2027" header

\begin{document}

\maketitle
% Preserve the ICLR header when fancyhdr scopes the title-box settings locally.
\ifdefined\iflatexml\else
\lhead{Published as a conference paper at ICLR 2027}
\fi

\begin{abstract}

Text-to-video diffusion models can produce visually convincing scenes in which objects move or interact implausibly.
A prompt may specify that two objects collide without describing how they move after impact.
We introduce \phymem{}, a plug-in interface that guides a frozen video diffusion Transformer with predictive representations of retrieved real videos.
\phymem{} matches prompts to video captions and compresses features from a frozen V-JEPA2 encoder into memory tokens. The interface refines each clip's tokens separately and supplies them as additional keys and values in self-attention.
On Wan2.1, we train only the $33.9$M parameters of the interface using approximately $0.8$K training videos.
Under matched inference settings, \phymem{} improves the PhyGenBench Final score by $12.9\%$ relative to native Wan2.1. On a balanced 120-prompt subset of VideoPhy2, the physical commonsense pass rate rises from $51.7\%$ to $61.7\%$ ($+10.0$ percentage points), with little change in semantic adherence.
In PhyGenBench ablations, V-JEPA2 memory outperforms Wan VAE memory on the category macro score. Prompt-matched references outperform shuffled ones, and the score peaks at three references.
In a human study, videos generated with references matching the target dynamics receive higher physical plausibility ratings than those generated with mismatched or repeated-frame references.
Code and project materials are available at \url{https://shphoebus.github.io/PhyMem/}.
\end{abstract}

\section{Introduction}
Recent video diffusion models have achieved remarkable progress in visual fidelity, temporal coherence, and text-video alignment~\citep{blattmann2023svd,blattmann2023videoldm,bartal2024lumiere}. Modern systems such as Latte~\citep{ma2024latte}, CogVideoX~\citep{yang2024cogvideox}, and Wan~\citep{wan2025} scale latent diffusion~\citep{rombach2022ldm} and diffusion Transformer architectures~\citep{peebles2023dit} to generate high-quality videos from text. Yet the resulting videos often remain more \emph{visually convincing} than \emph{physically faithful}. Physics-focused evaluations such as PhyGenBench~\citep{meng2024phygenbench} and VideoPhy2~\citep{bansal2025videophy2} reveal persistent failures in fine-grained physical processes and action-centric physical commonsense: inconsistent object interactions, implausible material transformations, unrealistic fluid dynamics, and smooth-looking motion that violates causal constraints. Figure~\ref{fig:qualitative-comparison} illustrates several representative cases where the native backbone produces visually plausible but physically incorrect temporal evolution.

One important limitation is an information gap: text prompts specify \emph{what} should happen in a scene but provide little evidence about \emph{how} the scene should physically unfold. Existing efforts to bridge this gap broadly fall into two categories. One line improves the generative backbone itself through scaling model capacity, data curation, and architecture design~\citep{blattmann2023svd,yang2024cogvideox,wan2025}. Another line injects physical structure through simulation-based guidance~\citep{liu2024physgen}, controllable dynamics~\citep{wang2025physctrl}, representation alignment~\citep{zhang2025videorepa}, latent physical knowledge~\citep{cao2024latentknowledge}, rule-derived context~\citep{zhang2025diffphy}, or inference-time world-model rewards~\citep{yuan2026wmreward}. While effective, these methods often require additional generator training, explicit physical assumptions, simulator access, or expensive inference-time optimization.

\begin{figure}
  \centering
  \includegraphics[width=\textwidth]{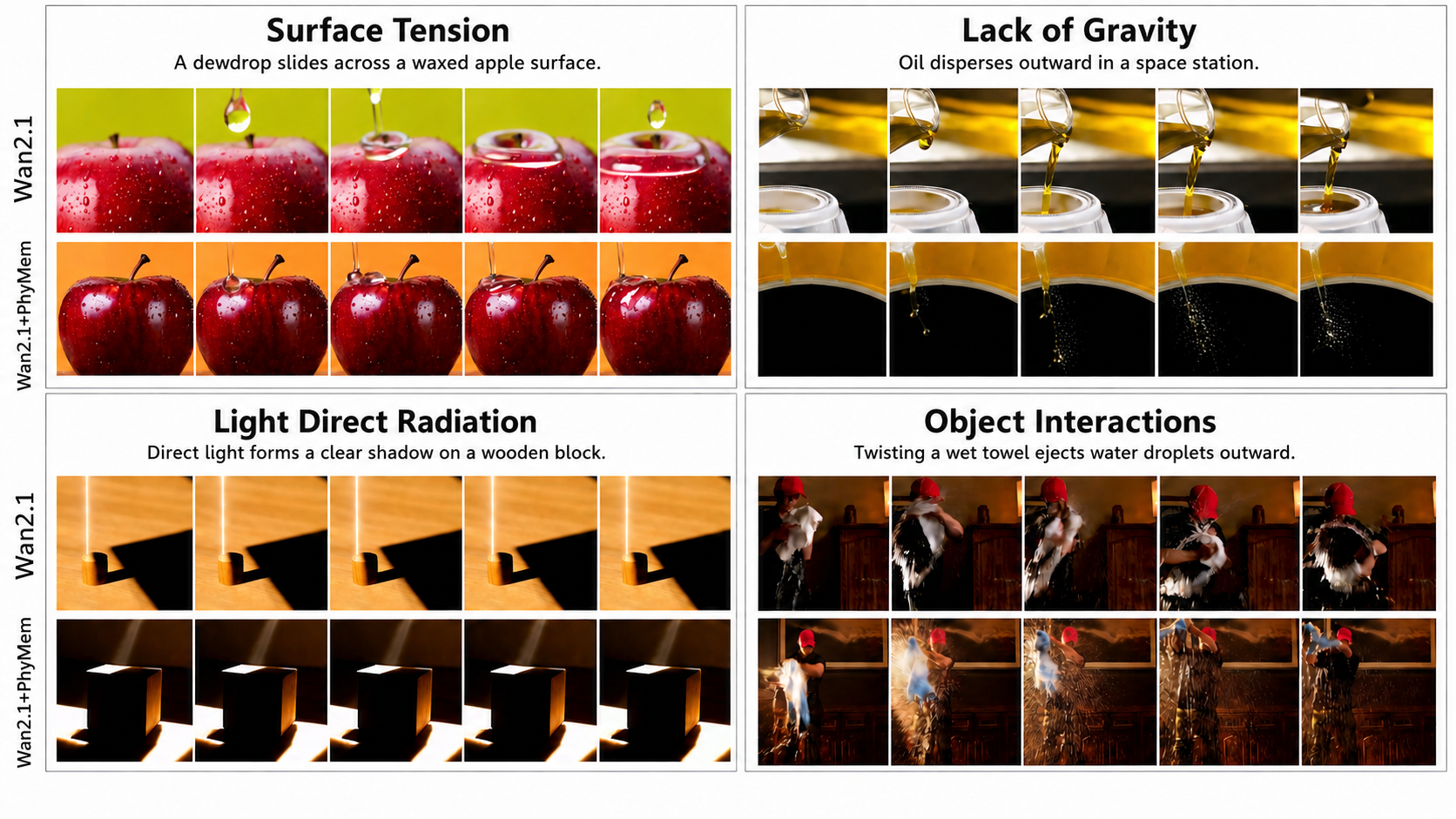}
    \caption{Qualitative comparisons on physics-aware prompts. Each example shows five sampled frames from native \wanbase{} (top) and \wanbase{} + \phymem{} (bottom). \phymem{} produces more physically plausible behavior across examples involving surface tension, microgravity, light and shadow, and object interactions.}

  \label{fig:qualitative-comparison}
\end{figure}

Real videos show how objects move, make contact, and respond to one another over time. World models and video encoders such as V-JEPA learn spatiotemporal representations through prediction~\citep{ha2018worldmodels,hafner2019planet,hafner2023dreamerv3,bardes2024vjepa}. V-JEPA2~\citep{vjepa2} scales this paradigm to video understanding, prediction, and planning. We use the term ``world-model memory'' for features extracted from retrieved clips by its frozen encoder. Retrieval-augmented generation offers a way to draw on examples beyond the information stored in model parameters~\citep{blattmann2022semiparametric,sheynin2022knndiffusion,chen2022reimagen,plugandplaymemory}. For video generation, the challenge is to preserve useful temporal information in a compact form that a pretrained generator can use during denoising.

\begin{quote}
  \emph{Can retrieved predictive video representations help a frozen video generator produce more physically plausible videos?}
\end{quote}

We propose \phymem{}, a plug-in memory interface for latent video diffusion Transformers with accessible self-attention layers. For each prompt, \phymem{} retrieves real videos by caption similarity and encodes them with V-JEPA2. It compresses each clip's features into a set of memory tokens that the video generator can attend to throughout denoising. Our main experiments use Wan2.1. We also test the interface on \href{https://github.com/Wan-Video/Wan2.2}{Wan2.2-TI2V-5B} (Section~\ref{subsec:controlled-main}).

We make three contributions.
\begin{itemize}[leftmargin=*]
  \item We introduce \phymem{}, which uses predictive representations from a pretrained video encoder to provide a frozen video generator with examples of how physical interactions unfold over time.
  \item We develop a lightweight module that refines each reference independently and injects the resulting memories as additional keys and values in self-attention. On Wan2.1, we train only the $33.9$M parameters of this module using approximately $0.8$K training videos.
  \item We show gains on PhyGenBench and VideoPhy2 under matched inference settings. Controlled ablations examine how memory source, prompt--reference alignment, and retrieval budget affect performance. Two human studies show that raters perceive improvements in physical plausibility and that matching the target dynamics yields the highest physical plausibility ratings.
\end{itemize}

\section{Related Work}

\paragraph{Diffusion models for video generation.}
Video generation builds on diffusion~\citep{ho2020ddpm}, latent diffusion~\citep{rombach2022ldm}, and spatiotemporal denoisers~\citep{blattmann2023svd,blattmann2023videoldm,bartal2024lumiere}. Diffusion Transformers~\citep{peebles2023dit} use self-attention~\citep{vaswani2017attention} to denoise latent patches. Latte~\citep{ma2024latte}, CogVideoX~\citep{yang2024cogvideox}, Open-Sora~\citep{zheng2024opensora}, and Wan2.1~\citep{wan2025} adapt this architecture to video by modeling interactions across space and time. We keep the video diffusion backbone frozen and introduce retrieved predictive representations through a lightweight self-attention memory interface.

\paragraph{Retrieval-augmented generation and memory mechanisms.}
Retrieval-augmented diffusion models condition image generation on visual or multimodal examples~\citep{blattmann2022semiparametric,sheynin2022knndiffusion,chen2022reimagen}. ReMoDiffuse~\citep{zhang2023remodiffuse} uses retrieved examples to guide text-driven human motion generation. For video generation, a retrieved clip may match the objects and setting in a prompt but depict different dynamics. For example, a clip of a ball rolling across a floor lacks the reversal of vertical motion that characterizes a bounce. We study this distinction in Section~\ref{subsec:human-eval}.

The closest related work is DiT-Mem~\citep{plugandplaymemory}, which learns a plug-and-play memory encoder that maps reference videos into compact tokens inserted into DiT self-attention layers while freezing the diffusion backbone. \phymem{} shares this reference-memory paradigm and studies frozen predictive video representations as a memory source. We compare with the released DiT-Mem checkpoint and examine representation source, reference relevance, and retrieval budget through diagnostic ablations. Expanding the context available to self-attention is also a goal in language modeling, where SelfExtend~\citep{jin2024llm} enables pretrained Transformers to process longer text sequences. In \phymem{}, a lightweight module expands the context with keys and values derived from V-JEPA2 features of the retrieved clips while preserving the native video query sequence.

\paragraph{V-JEPA2 world-model representations.}
World models learn latent dynamics for prediction, imagination, and planning~\citep{ha2018worldmodels,hafner2019planet,hafner2023dreamerv3}; foundation models such as Genie~\citep{bruce2024genie} extend this line toward interactive environments. JEPA methods learn by latent prediction rather than pixel reconstruction: I-JEPA~\citep{assran2023ijepa} applies this to images, V-JEPA~\citep{bardes2024vjepa} to video, and V-JEPA2~\citep{vjepa2} scales it to video understanding, prediction, and planning. Our predictive memory uses retrieved features from the frozen V-JEPA2 encoder, which was trained with a joint-embedding predictive objective.

\paragraph{Physics-aware video generation.}
Recent work improves physical plausibility in video generation by adding physical structure beyond text prompts. Simulation- and control-based methods such as PhysGen~\citep{liu2024physgen} and PhysCtrl~\citep{wang2025physctrl} explicitly recover or control physical trajectories. PhysDiff~\citep{yuan2023physdiff} incorporates physics-based motion priors into human motion diffusion. \citet{cao2024latentknowledge} use masked autoencoders and optical flow to extract static and dynamic cues for video generation. DiffPhy~\citep{zhang2025diffphy} uses a language model to infer physical rules from the prompt. Motion-prompting approaches~\citep{geng2024motionprompting} use trajectory-based conditioning for controllable generation. Representation-based approaches are particularly relevant to our work. WMReward~\citep{yuan2026wmreward} repurposes V-JEPA2 as an inference-time reward for physics alignment, and VideoREPA~\citep{zhang2025videorepa} transfers physics-aware relations from video foundation models through representation distillation.

\phymem{} instead uses retrieved world-model representations as soft temporal priors for a frozen video diffusion backbone, without explicit force parameters, simulator trajectories, inference-time search, or generator finetuning. We test the interface on Wan2.1 and Wan2.2 (Appendix~\ref{app:wan22-comparison}).

\paragraph{Evaluating physical plausibility.}
We use two benchmarks that probe different aspects of physical plausibility. PhyGenBench~\citep{meng2024phygenbench} tests fine-grained physical processes across four domains. VideoPhy2~\citep{bansal2025videophy2} scores physical commonsense and semantic adherence separately, distinguishing how plausible the depicted action is from how closely the video follows the prompt. Physics-IQ~\citep{wang2025phygeneval} probes physical understanding, while VBench~\citep{huang2024vbench} evaluates video generation more broadly.

\begin{figure*}[t]
  \centering
  \includegraphics[width=\textwidth]{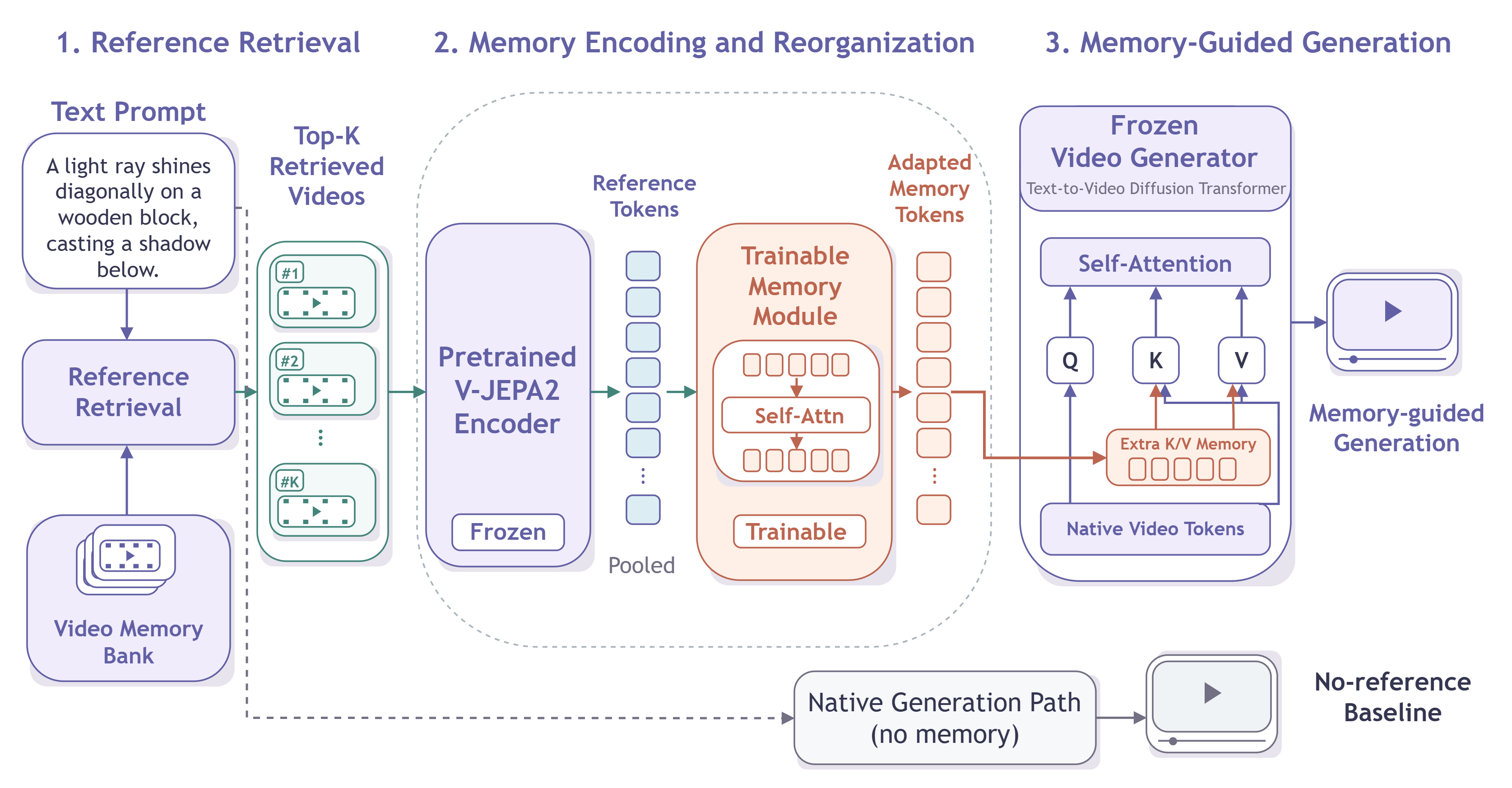}
    \caption{Overview of \phymem{}. For each text prompt, \phymem{} retrieves top-$K$ reference videos from a captioned video bank, encodes them with the frozen V-JEPA2 encoder to obtain world-model token grids, compresses these tokens into compact memories via 3D adaptive pooling, and reorganizes them through a lightweight self-attention memory module. The resulting memory sequence is injected into the self-attention layers of the frozen video diffusion backbone as additional key/value context, providing retrieved predictive guidance throughout denoising.}

  \label{fig:method-overview}
\end{figure*}

\section{Method}
\label{sec:method}

\subsection{Overview}
Given a text prompt $p$, our goal is to generate a video $\hat{\mathbf{y}}$ that remains semantically aligned with the prompt while exhibiting temporally coherent and physically plausible dynamics. \phymem{} assumes access to a captioned retrieval pool $\mathcal{D}$ of real videos and augments a frozen Transformer-based latent video diffusion backbone with retrieved world-model memories. For Wan2.1, we express this pipeline as
\begin{equation}
  p \;\to\; \{v_i\}_{i=1}^{K} \;\to\; \{\mathbf{M}_i\}_{i=1}^{K} \;\to\; \mathbf{R} \;\to\; \hat{\mathbf{y}},
\end{equation}
where $\{v_i\}_{i=1}^{K}$ are the top-$K$ retrieved reference videos, $\mathbf{M}_i \in \mathbb{R}^{N_m \times d_J}$ denotes the set of compressed predictive V-JEPA2 memory tokens extracted from reference $v_i$, and $\mathbf{R}$ is the reorganized memory sequence injected into the denoising Transformer. Figure~\ref{fig:method-overview} illustrates how \phymem{} retrieves clips, compresses V-JEPA2 tokens, reorganizes them through self-attention, and injects the resulting keys and values into the generator.

\subsection{Reference Retrieval and V-JEPA2 Memory Extraction}
\label{subsec:retrieval}

For each prompt $p$, we retrieve prompt-relevant real videos from $\mathcal{D}$ using dense text retrieval over captions:
\begin{equation}
  \{v_i\}_{i=1}^{K}
  = \operatorname{TopK}_{v\in\mathcal{D}}\;
  s\!\left(\phi_{\text{text}}(p),\,\phi_{\text{text}}(c(v))\right),
\end{equation}
where $c(v)$ is the caption of video $v$, $\phi_{\text{text}}(\cdot)$ is the text embedding model (GTE~\citep{li2023gte}), and $s(\cdot,\cdot)$ is the inner product between $\ell_2$-normalized embeddings. Retrieval results are precomputed with a FAISS index~\citep{douze2024faiss}; controlled retrieval-budget ablations use prefixes of the same cached top-5 list.

Each retrieved video is then encoded by the frozen stage-1 V-JEPA2 encoder~\citep{vjepa2}. After uniform frame sampling and V-JEPA2 preprocessing, the encoder produces a raw spatiotemporal token sequence:
\begin{equation}
  \tilde{\mathbf{M}}_i = E_{\text{JEPA}}(v_i) \in \mathbb{R}^{N_{\mathrm{raw}}\times d_J}.
\end{equation}
We reshape $\tilde{\mathbf{M}}_i$ into its spatiotemporal grid and apply parameter-free 3D adaptive average pooling to obtain compact memory tokens:
\begin{equation}
  \mathbf{M}_i = \operatorname{Pool}(\tilde{\mathbf{M}}_i)
  \in \mathbb{R}^{N_m\times d_J}.
\end{equation}
The term \emph{predictive} refers to the joint-embedding prediction objective used to pretrain V-JEPA2. At inference, \phymem{} extracts reference features using the V-JEPA2 encoder alone.

\subsection{Memory Reorganization and Key/Value Injection}
\label{subsec:injection}

The memory module $f_\psi$ converts retrieved V-JEPA2 tokens into Wan-compatible key/value memory.

\textbf{Positional and rank encoding.}
For each reference, we add a fixed sine-cosine positional encoding $\mathbf{P}\in\mathbb{R}^{N_m\times d_J}$ factorized over the temporal, height, and width axes, together with a learnable retrieval-rank embedding $\mathbf{e}_i\in\mathbb{R}^{d_J}$.

\textbf{Self-attention refinement.}
A reference-wise module $\Pi_\psi(\cdot)$, implemented as self-attention blocks followed by normalization and projection, maps the result to the Wan hidden dimension.

\textbf{Projection and gating.}
A learned scalar $\alpha$ controls overall memory strength. During training, we set $g_1=1$ when the top-ranked reference is available and sample $g_i$ uniformly from $[0.7,1)$ for each retained lower-ranked reference. Missing or dropped references have $g_i=0$. At inference, $g_i=1$ for all valid references. The memory sequence is
  \begin{equation}
    \mathbf{R}
    =
    \alpha\,
    \operatorname{Concat}_{i=1}^{K}
    \left[
    g_i\,
    \Pi_\psi\!\left(\mathbf{M}_i+\mathbf{P}+\mathbf{1}\mathbf{e}_i^\top\right)
    \right]
    \in \mathbb{R}^{(K \cdot N_m) \times d_W}.
  \end{equation}

This formulation keeps reference identity explicit until the final concatenation, so each retrieved clip is refined independently before its tokens enter the shared attention context.

\textbf{Key/value injection.}
Let $\mathbf{H}\in\mathbb{R}^{L\times d_W}$ be the native latent-token sequence at a Wan DiT self-attention layer. \phymem{} augments keys and values while keeping queries unchanged:
\begin{equation}
  \mathbf{Q} = \mathbf{H}W_Q,
  \qquad
  \mathbf{K} = [\mathbf{H};\,\mathbf{R}]W_K,
  \qquad
  \mathbf{V} = [\mathbf{H};\,\mathbf{R}]W_V,
\end{equation}
where $W_Q, W_K, W_V$ are frozen Wan attention projections and $d_h$ is the per-head attention dimension. The resulting attention update is:
\begin{equation}
  \mathbf{H}' =
  \operatorname{softmax}\!\left(\frac{\mathbf{Q}\,\mathbf{K}^\top}{\sqrt{d_h}}\right)\mathbf{V}.
\end{equation}
The memory extends the key and value sequences while the number of queries stays fixed. Each attention layer therefore returns one output per native video token. Removing the memory tokens recovers the original self-attention operation.

\subsection{Training and Inference}
\label{subsec:training}

We train the memory module with a flow-matching objective~\citep{lipman2022flow}. The Wan2.1 denoising Transformer, text encoder, and VAE remain frozen. Given a clean video latent $\mathbf{x}_0$ from the VAE encoder and Gaussian noise $\boldsymbol{\epsilon}\sim\mathcal{N}(0,I)$, we construct the noisy latent
\begin{equation}
  \mathbf{x}_t = (1-\sigma_t)\,\mathbf{x}_0 + \sigma_t\,\boldsymbol{\epsilon}.
\end{equation}
We update only the memory module parameters $\psi$ by minimizing
\begin{equation}
  \mathcal{L}
  =
  \mathbb{E}_{t,\boldsymbol{\epsilon},\mathbf{x}_0}
  \left[
  w(t)\,
  \bigl\|
  f_{\Theta,\psi}(\mathbf{x}_t,\,t,\,\mathbf{c},\,\mathbf{R}) - (\boldsymbol{\epsilon}-\mathbf{x}_0)
  \bigr\|_2^2
  \right],
\end{equation}
where $\mathbf{c}$ denotes text-conditioning features, $w(t)$ weights the loss at timestep $t$, and $f_{\Theta,\psi}$ combines the frozen Wan denoising Transformer (parameters $\Theta$) with the trainable memory module (parameters $\psi$). To reduce sensitivity to imperfect retrieval, we apply dropout and soft gating only to lower-ranked references during training (Appendix~\ref{app:masks-gates}).

At inference, \phymem{} uses all valid retrieved references with stochastic regularization disabled. The frozen Wan VAE decoder converts the denoised latents into video frames. Setting the memory sequence to empty gives the native Wan baseline for controlled evaluation. Appendix~\ref{app:impl} details the memory module, training hyperparameters, and generation settings.

\section{Experiments}
\label{sec:experiments}

\subsection{Experimental Setup}
We evaluate \phymem{} on two complementary physics-focused benchmarks.

\textbf{PhyGenBench}~\citep{meng2024phygenbench} contains $160$ prompts across four domains: Mechanics (e.g., gravity, elasticity, stress), Optics (e.g., reflection, refraction), Thermal (e.g., melting, combustion), and Material (e.g., solubility, hardness). In our implementation, a vision-language model scores individual frames, temporal order across three frames, and physical plausibility across the video. Each stage yields a score in $[0,3]$. For each prompt, we round the mean of the three scores to the nearest integer and divide by three. \emph{Final} averages these normalized scores across prompts. \emph{Cat.\ Macro} gives equal weight to the four domain means. We compute relative gains before rounding for display and report subcategory changes on the original 0--3 scale. The \emph{non-tie (NT) win rate} is the percentage of wins among prompts with unequal scores.

\textbf{VideoPhy2}~\citep{bansal2025videophy2} evaluates action-centric physical commonsense. We sample 120 prompts from the official test set, balancing difficulty, activity types, and interaction types where possible. We use VideoPhy2-AutoEval to score both models on this fixed subset. \emph{Semantic Adherence (SA)} measures how well the video matches the prompt, and \emph{Physical Commonsense (PC)} measures whether the action obeys physical laws. Both use a $1$--$5$ scale. The \emph{Joint Score} is the percentage of videos with both $\mathrm{SA}\geq 4$ and $\mathrm{PC}\geq 4$.

We denote the native no-reference generator by \wanbase{} and the same generator with retrieved memory by \wanours{}. Both use identical prompts, a fixed generation seed ($42$), $33$ frames at $832{\times}480$, $40$ sampling steps, and a guidance scale of $5.0$. We reuse precomputed retrieval results across experiments and cache reference features for all V-JEPA2 variants. Appendix~\ref{app:additional-exp} details the evaluation protocols and benchmark subsets. Appendix~\ref{app:impl} describes the retrieval bank, generation settings, and memory dimensions.

\subsection{Overall Performance}
On PhyGenBench, \phymem{} improves the category macro score by $13.6\%$ relative to the matched \wanbase{} baseline. Table~\ref{tab:phygen-broader} reports scores for all four domains alongside externally reported results for open- and closed-source models. Mechanics shows the largest absolute gain ($0.50$ to $0.63$). Figure~\ref{fig:subcategory-extremes} shows the physical processes with the largest gains and declines. Appendix~\ref{app:subcategory-analysis} provides the full breakdown.

\begin{table*}[t]
  \caption{PhyGenBench domain scores on $[0,1]$ (higher is better). For external models, the last column gives the averages reported by \citet{meng2024phygenbench} under model-specific settings. For the matched Wan2.1 pair, it gives the unweighted mean of the four domain scores (Cat.\ Macro). Bold marks the higher score within the pair.}
  \label{tab:phygen-broader}
  \centering
  \small
  \resizebox{\textwidth}{!}{%
  \begin{tabular}{lllccccc}
    \toprule
    Group & Model & Size & Mechanics & Optics & Thermal & Material & Avg. \\
    \midrule
    \multirow{3}{*}{Closed-source context} & Pika 1.0~\citep{pika2024platform} & N/A & 0.35 & 0.56 & 0.43 & 0.39 & 0.44 \\
    & Gen-3~\citep{runway2024gen3} & N/A & 0.45 & 0.57 & 0.49 & 0.51 & 0.51 \\
    & Kling~\citep{kling2024ai} & N/A & 0.45 & 0.58 & 0.50 & 0.40 & 0.49 \\
    \midrule
    \multirow{5}{*}{Open-source context} & CogVideoX~\citep{yang2024cogvideox} & 2B & 0.38 & 0.43 & 0.34 & 0.39 & 0.39 \\
    & CogVideoX & 5B & 0.39 & 0.55 & 0.40 & 0.42 & 0.45 \\
    & Open-Sora V1.2~\citep{zheng2024opensora} & 1.1B & 0.43 & 0.50 & 0.44 & 0.37 & 0.44 \\
    & LaVie~\citep{wang2023lavie} & 860M & 0.30 & 0.44 & 0.38 & 0.32 & 0.36 \\
    & Vchitect 2.0~\citep{fan2025vchitect} & 2B & 0.41 & 0.56 & 0.44 & 0.37 & 0.45 \\
    \midrule
    \multirow{2}{*}{Reproduced Wan2.1} & \wanbase{} & 1.3B & 0.50 & 0.69 & 0.32 & 0.33 & 0.46 \\
    & \wanours{} & 1.3B & \textbf{0.63} & \textbf{0.71} & \textbf{0.34} & \textbf{0.42} & \textbf{0.52} \\
    \bottomrule
  \end{tabular}%
  }
\end{table*}

\subsection{Controlled Physics Evaluation}
\label{subsec:controlled-main}

Table~\ref{tab:controlled-main} reports the paired benchmark results. On PhyGenBench, \phymem{} improves the Final score by $12.9\%$ relative to native \wanbase{} and wins $64.8\%$ of non-tied comparisons. Scores improve across all three stages, covering single-frame plausibility, temporal consistency, and full-video physical correctness.

On the 120-prompt VideoPhy2 subset, \phymem{} improves mean physical commonsense (PC) from $3.58$ to $3.73$ and raises the PC$\geq 4$ pass rate from $51.7\%$ to $61.7\%$ ($+10.0$ percentage points). The Joint pass rate increases from $15.8\%$ to $20.8\%$, while semantic adherence remains largely unchanged (mean SA of $3.04$ versus $3.02$, with an SA$\geq 4$ pass rate of $24.2\%$ for both). The five-rater human evaluation in Section~\ref{subsec:human-eval} corroborates this pattern.

\begin{table*}[t]
  \caption{Controlled results under matched inference settings. PhyGenBench reports normalized stage scores, the aggregate Final score, and the non-tie win rate (NT Win). VideoPhy2 reports SA and PC means and pass rates. Joint requires both SA$\geq4$ and PC$\geq4$. Bold marks the better value or both values in a tie.}
  \label{tab:controlled-main}
  \centering
  \small
  \setlength{\tabcolsep}{3.8pt}
  \renewcommand{\arraystretch}{1.00}
  \resizebox{0.96\textwidth}{!}{%
  \begin{tabular}{lcccccccccc}
    \toprule
    & \multicolumn{5}{c}{PhyGenBench} & \multicolumn{5}{c}{VideoPhy2} \\
    \cmidrule(lr){2-6} \cmidrule(lr){7-11}
    Method & Stage 1 & Stage 2 & Stage 3 & Final & NT Win & SA & PC & SA$\geq 4$ & PC$\geq 4$ & Joint \\
    \midrule
    \wanbase{} & 0.448 & 0.385 & 0.615 & 0.483 & 35.2\% & \textbf{3.04} & 3.58 & \textbf{24.2\%} & 51.7\% & 15.8\% \\
    \wanours{} & \textbf{0.513} & \textbf{0.452} & \textbf{0.694} & \textbf{0.546} & \textbf{64.8\%} & 3.02 & \textbf{3.73} & \textbf{24.2\%} & \textbf{61.7\%} & \textbf{20.8\%} \\
    \bottomrule
  \end{tabular}%
  }
\end{table*}

\begin{figure}[!tbp]
  \centering
  \begin{minipage}[t]{0.48\textwidth}
    \centering
    \includegraphics[width=\linewidth]{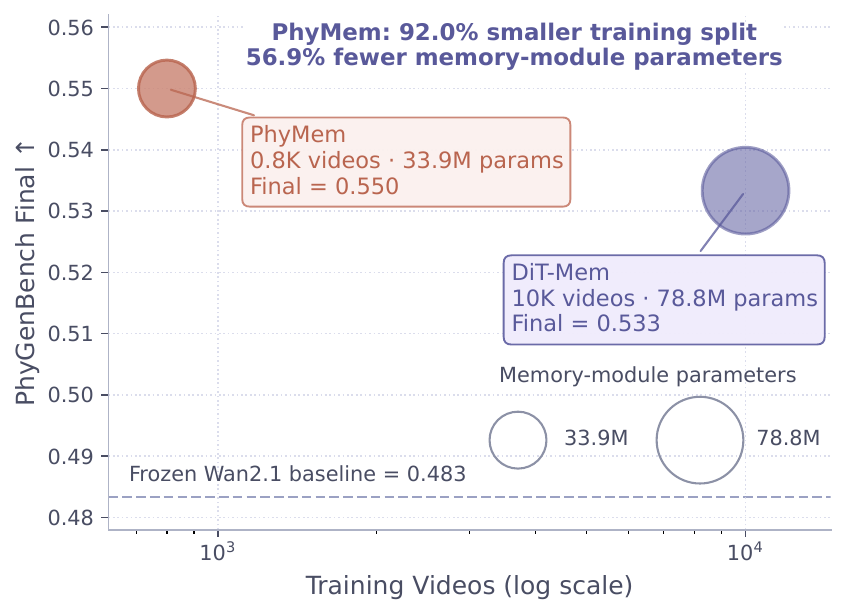}
  \caption{Training data and parameter efficiency on 80 PhyGenBench prompts. Bubble area is proportional to the number of parameters in each memory module. The dashed line shows the Final score of native Wan2.1.}
  \label{fig:ditmem-efficiency}
  \end{minipage}\hfill
  \begin{minipage}[t]{0.44\textwidth}
    \centering
    \includegraphics[width=\linewidth]{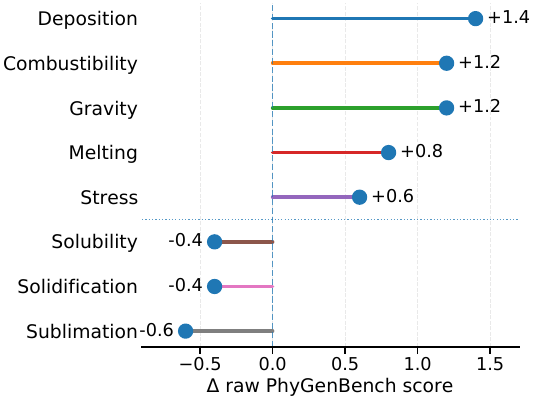}
  \caption{The five largest gains and three largest declines by PhyGenBench subcategory relative to native Wan2.1. Changes are in points on the original 0--3 scale.}
  \label{fig:subcategory-extremes}
  \end{minipage}
\end{figure}

\paragraph{Efficiency comparison with DiT-Mem.}
On the 80-prompt PhyGenBench subset from Section~\ref{subsec:mechanism-ablation}, \phymem{} achieves a Final score of $0.550$ versus $0.533$ for DiT-Mem~\citep{plugandplaymemory} on Wan2.1-1.3B (Figure~\ref{fig:ditmem-efficiency}). We counted $78.8$M parameters in the \href{https://huggingface.co/Thrcle/DiT-Mem-1.3B}{released DiT-Mem memory checkpoint}. The \phymem{} interface has $33.9$M parameters, $56.9\%$ fewer. With each method trained using its own recipe, \phymem{} uses a $92.0\%$ smaller task-specific training split ($0.8$K vs.\ $10$K videos), excluding V-JEPA2 pretraining.

\paragraph{Extending \phymem{} to Wan2.2.}
To test whether a larger video generator also benefits from retrieved memories, we train a separate memory interface for Wan2.2-TI2V-5B. This interface projects V-JEPA2 features into the hidden space of Wan2.2 while both the encoder and the generator remain frozen. For each prompt, we generate one video with native Wan2.2 and one with \phymem{} using three retrieved clips. Both runs use the same seed ($42$), 40 UniPC steps, and a guidance scale of $5.0$. Each video contains 33 frames at $832{\times}480$ resolution.

Averaged over the 160 PhyGenBench prompts, the Final score rises from $0.398$ to $0.423$ (Table~\ref{tab:wan22-paired}). Scores increase at all three stages, with the largest absolute gain in the full-video assessment ($0.442$ to $0.463$). The category macro score rises from $0.374$ to $0.404$. Appendix~\ref{app:wan22-comparison} reports the domain scores, generation protocol, and additional comparisons.

\begin{table}[!t]
  \caption{Paired PhyGenBench results on Wan2.2-TI2V-5B. Both variants use the same 160 prompts and generation settings. Final gives equal weight to each prompt, while Cat.\ Macro gives equal weight to each of the four domains.}
  \label{tab:wan22-paired}
  \centering
  \small
  \setlength{\tabcolsep}{3pt}
  \begin{tabular*}{\linewidth}{@{\extracolsep{\fill}}lccccc@{}}
    \toprule
    Method & Stage 1 & Stage 2 & Stage 3 & Final & Cat.\ Macro \\
    \midrule
    Wan2.2 & 0.485 & 0.327 & 0.442 & 0.398 & 0.374 \\
    Wan2.2+\phymem{} & \textbf{0.496} & \textbf{0.344} & \textbf{0.463} & \textbf{0.423} & \textbf{0.404} \\
    \bottomrule
  \end{tabular*}
\end{table}

\subsection{Ablation Study}
\label{subsec:mechanism-ablation}

We conduct three controlled ablations on a fixed 80-prompt PhyGenBench diagnostic subset to examine the effects of memory source, prompt--reference alignment, and retrieval budget. Table~\ref{tab:mechanism-ablation} summarizes the first two ablations, and Figure~\ref{fig:budget-ablation} shows the effect of retrieval budget.

\begin{table}[!ht]
  \caption{Memory source and reference relevance on a fixed 80-prompt PhyGenBench diagnostic subset. Domain scores and Cat.\ Macro follow Table~\ref{tab:phygen-broader} (normalized to $[0,1]$, higher is better). We hold the prompts, generation settings, and evaluator fixed across variants. Table~\ref{tab:controlled-main} reports the main results on all 160 PhyGenBench prompts. Bold marks the best value in each metric column within each ablation block.}
  \label{tab:mechanism-ablation}
  \centering
  \small
  \setlength{\tabcolsep}{4pt}
  \begin{tabular*}{\linewidth}{@{\extracolsep{\fill}}llcccccc@{}}
    \toprule
    Block & Variant & $K$ & Mechanics & Optics & Thermal & Material & Cat. Macro \\
    \midrule
    \multirow{2}{*}{Memory source} & Wan VAE memory & 3 & 0.58 & 0.67 & 0.42 & \textbf{0.38} & 0.51 \\
    & V-JEPA2 memory & 3 & \textbf{0.63} & \textbf{0.77} & \textbf{0.51} & 0.30 & \textbf{0.55} \\
    \midrule
    \multirow{3}{*}{Reference relevance} & No references & 0 & 0.49 & 0.65 & 0.31 & \textbf{0.35} & 0.45 \\
    & Shuffled references & 3 & 0.53 & 0.65 & 0.38 & 0.32 & 0.47 \\
    & Top-$K$ references & 3 & \textbf{0.63} & \textbf{0.77} & \textbf{0.51} & 0.30 & \textbf{0.55} \\
    \bottomrule
  \end{tabular*}%
\end{table}

\paragraph{Effect of memory source.}
We compare V-JEPA2 features with generator-native Wan VAE latents under the same retrieval setting ($K{=}3$) and memory-token budget (Appendix~\ref{app:vae-memory-baseline}). V-JEPA2 memory achieves a higher category macro score ($0.55$ vs.\ $0.51$, $+7.8\%$ relative) and higher scores in three of the four physical domains.

\paragraph{Effect of reference relevance.}
We randomly permute the assignment of retrieved reference lists to prompts while preserving the reference count, memory format, and injection mechanism (Appendix~\ref{app:retrieval-diagnostic-protocol}). At $K{=}3$, the category macro score is $0.55$ with prompt-matched references and $0.47$ with shuffled references. Without references ($K{=}0$), the score is $0.45$. The gap between matched and shuffled references suggests that prompt--reference alignment contributes to the gain beyond the additional key/value capacity.

\noindent
\begin{minipage}[t]{0.38\textwidth}
  \vspace{0pt}
  \centering
  \includegraphics[width=0.92\linewidth]{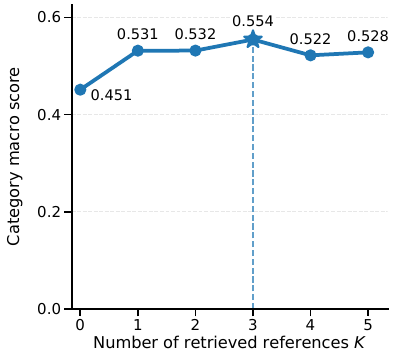}
  \captionof{figure}{Retrieval-budget ablation. The category macro score peaks at $K{=}3$ on the 80-prompt PhyGenBench diagnostic subset.}
  \label{fig:budget-ablation}
\end{minipage}\hfill
\begin{minipage}[t]{0.59\textwidth}
  \vspace{0pt}
  \paragraph{Retrieval relevance audit.}
We manually reviewed the top three references for each of 20 prompts. Physical relevance required the same or a closely related physical process beyond any overlap in objects or scenes. Caption-based retrieval returned at least one physically relevant clip for 13 of the 20 prompts (65.0\%).

\vspace{12pt}\paragraph{Effect of retrieval budget.}
We disable reference memory at $K{=}0$. For $K{=}1,\ldots,5$, we take the first $K$ entries from the same cached top-5 list for each prompt, keeping the retrieval backend and ranking fixed. As shown in Figure~\ref{fig:budget-ablation}, the category macro score rises from $0.451$ without references to $0.531$ with one reference and peaks at $0.554$ with three. Adding more references yields no further improvement in this setting.

\end{minipage}

\subsection{Human Evaluation}
\label{subsec:human-eval}

We use two five-rater studies to examine whether \phymem{} improves perceived physical plausibility and how the dynamics of the reference clips affect the generated videos.

\paragraph{Paired comparison.}
For each of 120 VideoPhy2 prompts (60 hard and 60 non-hard), five raters independently scored videos generated by \wanbase{} and \wanours{}. We randomized the left--right order for each rater and hid the model identities. Appendix~\ref{app:human-four-rater} details the scoring rubric and bootstrap procedure.

Table~\ref{tab:human-four-rater} shows that \phymem{} improves human-rated physical plausibility (PC) on both hard and non-hard prompts. The mean paired gain is $+0.288$ on a four-point scale (95\% CI $[0.165, 0.413]$). Raters gave higher mean PC scores to \wanours{} on 57 prompts and to \wanbase{} on 23, with 40 ties. The two methods receive similar mean ratings for semantic adherence, action completion, and subject-motion intensity.

\begin{table}[!ht]
  \caption{\textbf{Blinded comparison on 120 VideoPhy2 prompts.} $\Delta$ is the mean paired difference (\wanours{} minus \wanbase{}) with a 95\% bootstrap confidence interval (CI). W/T/L counts prompt-level wins, ties, and losses for \wanours{}. PC, semantic adherence (SA), and motion use 1--4 scales. Action completion uses a 0--2 scale.}
  \label{tab:human-four-rater}
  \centering
  \small
  \setlength{\tabcolsep}{3pt}
  \begin{tabular*}{\linewidth}{@{\extracolsep{\fill}}lccrcc@{}}
    \toprule
    Measure & \wanbase{} & \wanours{} & $\Delta$ & 95\% CI & W/T/L \\
    \midrule
    PC, all prompts & 2.433 & \textbf{2.722} & $+0.288$ & $[0.165, 0.413]$ & 57/40/23 \\
    \quad Hard ($n{=}60$) & 2.343 & \textbf{2.577} & $+0.233$ & $[0.060, 0.410]$ & 26/22/12 \\
    \quad Non-hard ($n{=}60$) & 2.523 & \textbf{2.867} & $+0.343$ & $[0.173, 0.520]$ & 31/18/11 \\
    \midrule
    SA & 2.585 & 2.617 & $+0.032$ & $[-0.005, 0.068]$ & 18/96/6 \\
    Action completion & 1.947 & 1.945 & $-0.002$ & $[-0.005, 0.000]$ & 0/119/1 \\
    Motion intensity & 3.793 & 3.792 & $-0.001$ & $[-0.013, 0.010]$ & 2/116/2 \\
    \bottomrule
  \end{tabular*}
\end{table}

\paragraph{Reference dynamics.}
For 40 prompts, we hold the \wanours{} model and generation settings fixed and vary only the three reference clips. In \textbf{A (matched dynamics)}, the clips show the target interaction. In \textbf{B (mismatched dynamics)}, they show similar objects or scenes with different motion. For example, when the prompt asks for grains to be poured into a container, A shows the grains falling into the container and B shows them being stirred. In \textbf{C (repeated frame)}, we repeat one frame from each corresponding clip in A.

Five raters independently scored all 120 outputs (600 ratings per measure) without seeing the references or the condition labels. Appendix~\ref{app:reference-dynamics-human} describes the reference selection and evaluation protocol.

As shown in Table~\ref{tab:abc-human-means}, mean PC is highest for A ($2.875$), followed by B ($2.560$) and C ($2.400$). The paired PC gain for A over B is $+0.315$ (95\% CI $[0.100, 0.545]$), with 19/18/3 wins/ties/losses across the 40 prompts. The gain for A over C is $+0.475$ (95\% CI $[0.215, 0.750]$), with 26/9/5 wins/ties/losses. All five raters individually rank mean PC as A $>$ B $>$ C. Conditions A and B yield nearly identical semantic adherence and identical mean scores for interaction completion and subject-motion intensity. These results support the importance of target-compatible reference dynamics and suggest that time-varying reference content provides additional benefits over static snapshots of the same clips.

\begin{table}[!ht]
  \caption{\textbf{Human evaluation of reference dynamics on 40 prompts.} All conditions use \wanours{} with $K{=}3$ references. Scores are averaged over five raters. PC, SA, and motion intensity use 1--4 scales, and interaction completion uses a 0--2 scale.}
  \label{tab:abc-human-means}
  \centering
  \small
  \setlength{\tabcolsep}{6pt}
  \begin{tabular*}{\linewidth}{@{\extracolsep{\fill}}lcccc@{}}
    \toprule
    Reference condition & PC & SA & Interaction completion & Motion intensity \\
    \midrule
    A: matched dynamics & \textbf{2.875} & 2.640 & 1.475 & 3.080 \\
    B: mismatched dynamics & 2.560 & 2.635 & 1.475 & 3.080 \\
    C: repeated frame & 2.400 & 2.595 & 1.420 & 3.085 \\
    \bottomrule
  \end{tabular*}
\end{table}

% The frames below are lossless extracts of the original figure viewports.
% Beam: 5. Egg: 1, 3, 5 (approach, impact, rebound).
\begin{figure}[!t]
  \centering
  \newlength{\caseframesize}
  \setlength{\caseframesize}{.188\linewidth}
  \newcommand{\caselabel}[1]{%
    \raisebox{-.5\height}{\rotatebox{90}{\fontsize{8}{9}\selectfont\bfseries #1}}}
  \newcommand{\casearrow}{%
    \makebox[\dimexpr3\caseframesize+5pt\relax]{\footnotesize Earlier\enspace\rightarrowfill\enspace Later}}
  {\small\sffamily
  \begin{tabular}{@{}c@{\hspace{5pt}}c@{\hspace{9pt}}c@{\hspace{2.5pt}}c@{\hspace{2.5pt}}c@{}}
    & \textbf{(a) Light beam} & \multicolumn{3}{@{}c@{}}{\textbf{(b) Egg impact}} \\
    \cmidrule(r{4.5pt}){2-2}\cmidrule(l{4.5pt}){3-5}
    \caselabel{Wan2.1} &
    \raisebox{-.5\height}{\includegraphics[width=\caseframesize]{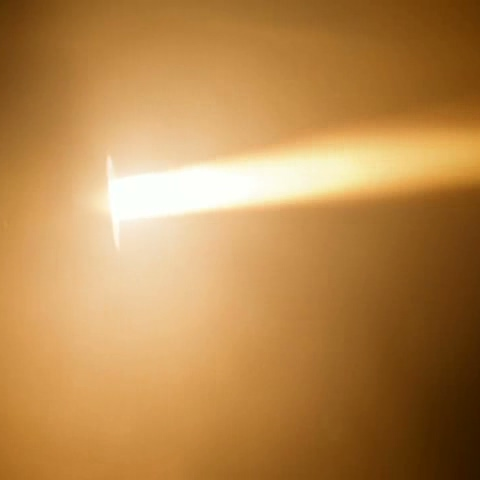}} &
    \raisebox{-.5\height}{\includegraphics[width=\caseframesize]{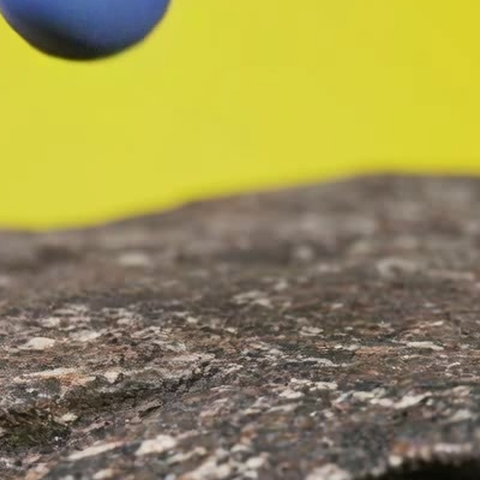}} &
    \raisebox{-.5\height}{\includegraphics[width=\caseframesize]{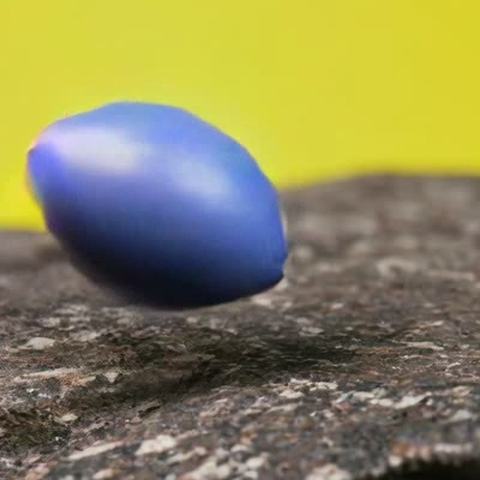}} &
    \raisebox{-.5\height}{\includegraphics[width=\caseframesize]{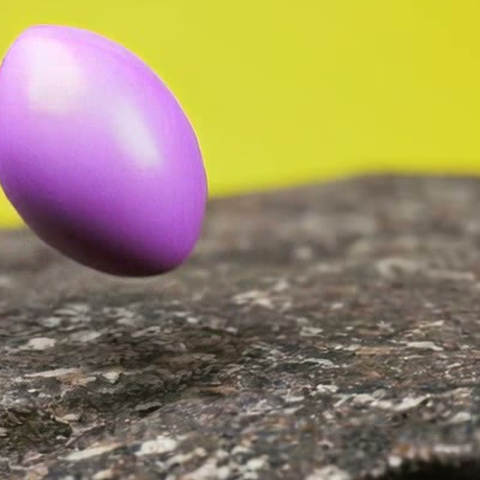}} \\
    \noalign{\vskip 2.5pt}
    \caselabel{Wan2.1+PhyMem} &
    \raisebox{-.5\height}{\includegraphics[width=\caseframesize]{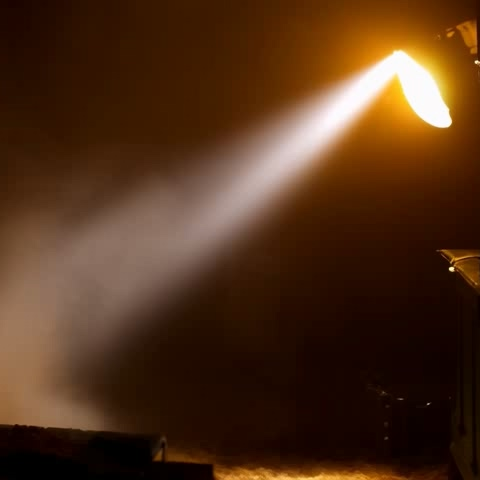}} &
    \raisebox{-.5\height}{\includegraphics[width=\caseframesize]{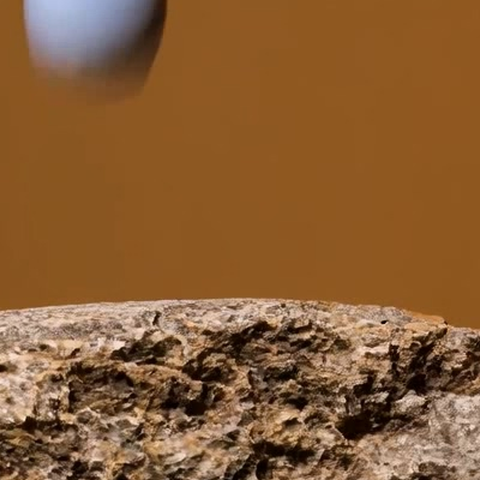}} &
    \raisebox{-.5\height}{\includegraphics[width=\caseframesize]{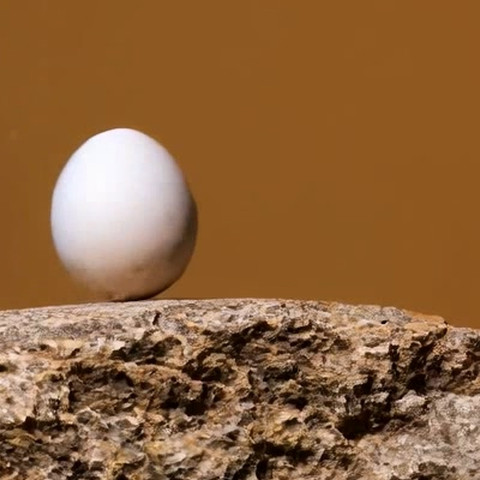}} &
    \raisebox{-.5\height}{\includegraphics[width=\caseframesize]{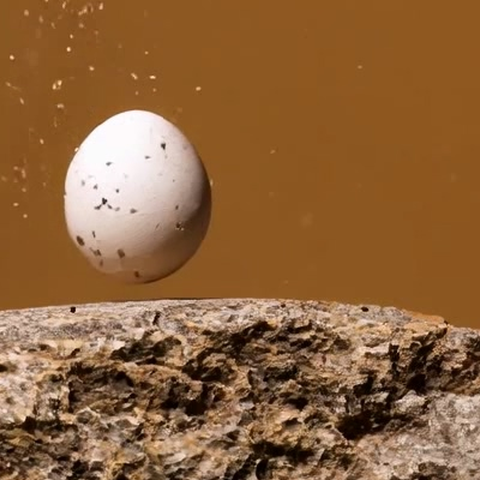}} \\
    \noalign{\vskip 4pt}
    &  & \multicolumn{3}{@{}c@{}}{\casearrow} \\
  \end{tabular}\par}
  \caption{\textbf{Residual failure cases.} \textbf{(a)} A flashlight shines through a dusty room. With \phymem{}, the beam is more distinct, but its direction does not align precisely with the flashlight. \textbf{(b)} The prompt describes a fragile egg thrown forcefully against a rock. In the native video, the egg changes from blue to purple as it bounces. With \phymem{}, the egg retains its shape more consistently but rebounds without visibly cracking.}
  \label{fig:failure-cases}
\end{figure}

\section{Discussion and Limitations}
\label{sec:discussion}

The reference study in Section~\ref{subsec:human-eval} highlights the value of matching the dynamics of the target interaction. Raters judged videos generated with matched references more physically plausible than those generated with mismatched references, even though the two conditions had nearly identical semantic adherence and identical mean ratings for interaction completion and motion intensity. These conditions used different clips, so scene details could also contribute to the gap. The repeated-frame comparison held the source clips fixed. Physical plausibility ratings fell when a single frame replaced each clip's temporal sequence, supporting the value of motion information beyond static appearance.

Our retrieval system ranks clips by caption similarity. The category macro score peaked at three references in the budget ablation (Figure~\ref{fig:budget-ablation}). This result and the reference study motivate a more selective retrieval strategy that considers both caption similarity and how closely each clip's dynamics match the target interaction.

\phymem{} provides soft guidance during denoising. Figure~\ref{fig:failure-cases} illustrates its limits with a misaligned light beam and an egg that shows no visible fracture on impact. Since vision-language models can miss subtle physical errors, we complement automatic scores with human judgments (Section~\ref{subsec:human-eval}). Our experiments cover Wan2.1-T2V-1.3B and Wan2.2-TI2V-5B (Appendix~\ref{app:wan22-comparison}) with a single generation seed. Further evaluation across seeds and model families would test the robustness of these gains.

\section{Conclusion}

We present \phymem{}, a lightweight trainable memory interface that converts predictive V-JEPA2 representations of retrieved real videos into key/value memory for a frozen video diffusion backbone. Under matched inference settings, \phymem{} improves physical plausibility on PhyGenBench and physical commonsense on VideoPhy2 while largely preserving semantic adherence. Additional experiments on Wan2.2-TI2V-5B demonstrate that the approach also benefits a larger video generator on PhyGenBench. Controlled ablations show that the effectiveness of retrieved memory depends on the representation source, prompt--reference alignment, and retrieval budget. Human evaluations further support the importance of target-compatible, time-varying reference dynamics. These findings suggest that retrieved predictive memories can complement text prompts with information about how physical interactions unfold, improving physical plausibility without fine-tuning the video generator.

\clearpage
\section*{AI use statement}
The core research idea and proposed method in this work were conceived and developed by the authors. Generative AI assistants were used in an assistive role to provide feedback on methodology and experimental design, refine research hypotheses and their scope, and support the interpretation of experimental results. We also used these tools for literature discovery and search, manuscript drafting and revision, reference formatting, research code development and debugging, visualization, and the creation and refinement of scientific figures. AI-assisted outputs were reviewed by the authors; experimental claims were checked against experimental records and source code, and cited references were verified against original sources where applicable.

Separately, vision-language models are used as automated evaluators in some benchmark evaluations, as described in the corresponding evaluation protocols. These models are part of the experimental evaluation pipeline rather than assistance in manuscript preparation.

The authors take responsibility for the final content of this work, including the accuracy of its claims, reported results, citations, code, and AI-assisted text and artifacts.

\section*{Ethics statement}
Improving the plausibility of generated videos can support creative and educational applications, but may also make misleading synthetic content more convincing. Generated clips should be identified as synthetic, and physical plausibility should not be treated as evidence of factual accuracy or suitability for safety-critical decisions. Our use of existing video datasets and pretrained models inherits potential biases and privacy concerns; reuse and redistribution should respect the original data and model terms and the rights of depicted individuals. Both human evaluation studies report aggregate ratings without disclosing annotator identities. Appendices~\ref{app:human-four-rater} and~\ref{app:reference-dynamics-human} describe the study designs and annotation protocols.

\section*{Reproducibility statement}
Section~\ref{sec:method} describes the memory interface and training procedure, and Section~\ref{sec:experiments} specifies the experimental setup and evaluation protocols. Appendix~\ref{app:additional-exp} provides benchmark details and the VideoPhy2 human evaluation protocol. Appendix~\ref{app:impl} documents retrieval-bank construction, data splits, training and inference settings, training resources and inference costs, memory configuration, and ablation protocols. Appendix~\ref{app:wan22-comparison} details the Wan2.2 experiments and comparisons with additional baselines. Section~\ref{subsec:human-eval} reports results from both human evaluation studies. Appendix~\ref{app:reference-dynamics-human} provides the reference-dynamics protocol and examples.

\bibliographystyle{iclr2027_conference}
\bibliography{references}

\clearpage
\appendix
\section*{\Large Appendix}
\setcounter{table}{0}
\setcounter{figure}{0}
\renewcommand{\thetable}{A\arabic{table}}
\renewcommand{\thefigure}{A\arabic{figure}}
\renewcommand{\theHtable}{A\arabic{table}}
\renewcommand{\theHfigure}{A\arabic{figure}}

\section{Additional Qualitative Analysis}
\label{app:qualitative-analysis}

\subsection{Additional Qualitative Comparisons}
\label{app:additional-qualitative}

Figure~\ref{fig:app-qualitative-comparisons} provides additional qualitative comparisons beyond the representative cases shown in Figure~\ref{fig:qualitative-comparison}. Across these prompts, \phymem{} more consistently preserves physically plausible temporal evolution, while the native baseline more often exhibits weaker interaction structure, appearance drift, or less convincing material response.

\begin{figure*}[t]
  \centering
  \includegraphics[width=\textwidth,height=0.90\textheight,keepaspectratio]{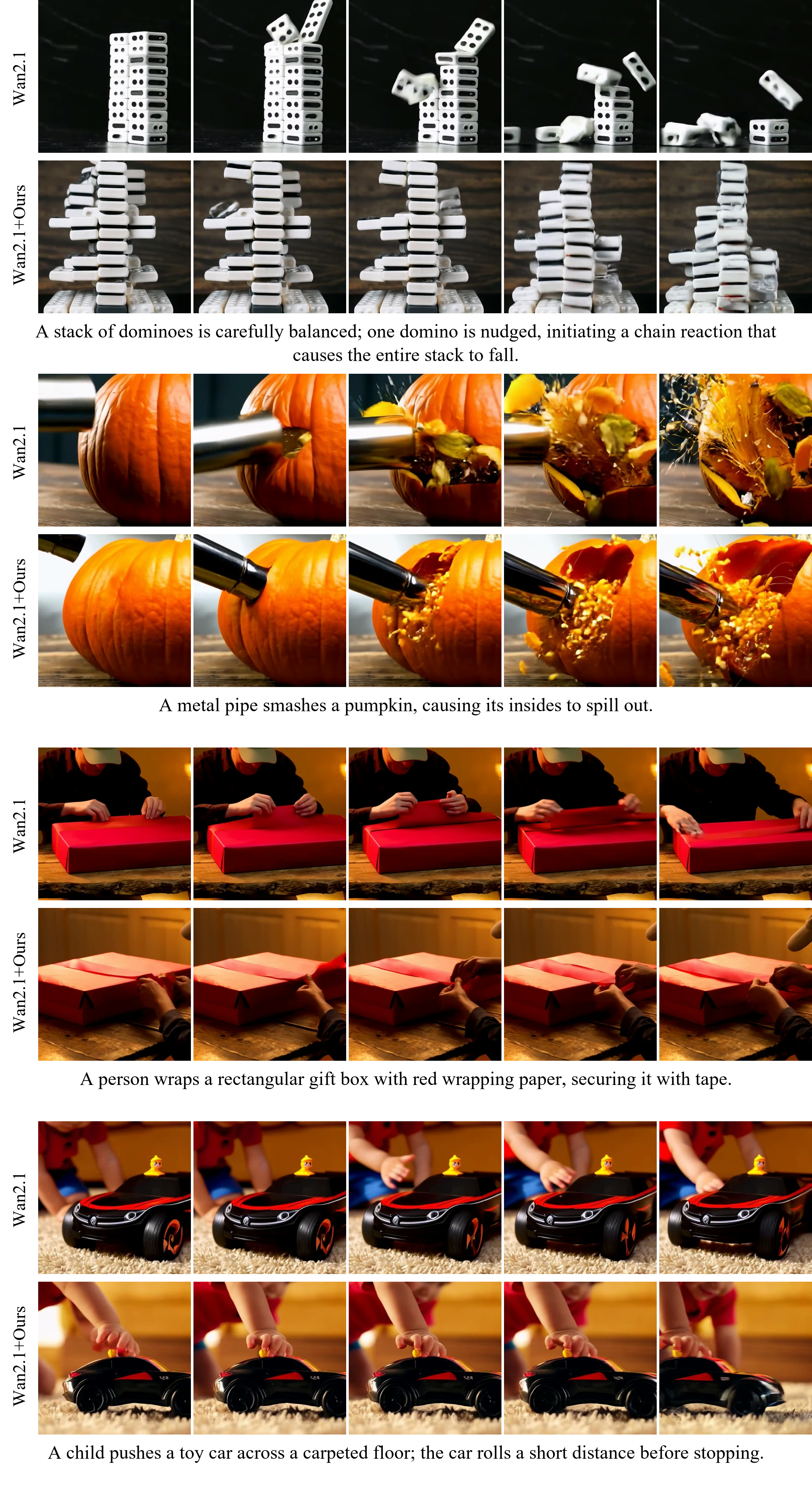}
  \caption{Additional qualitative comparisons on representative physics-aware prompts. Each example shows sampled frames from the native \wanbase{} baseline and \wanours{} under matched inference settings, illustrating improved temporal evolution and physical plausibility across diverse scene types.}
  \label{fig:app-qualitative-comparisons}
\end{figure*}

\subsection{Retrieval-Augmented Generation Examples}
\label{app:retrieval-examples}

Figure~\ref{fig:app-retrieval-examples} pairs generated frames with the retrieval candidates for each prompt.

\begin{figure*}[t]
  \centering
  \includegraphics[width=\textwidth]{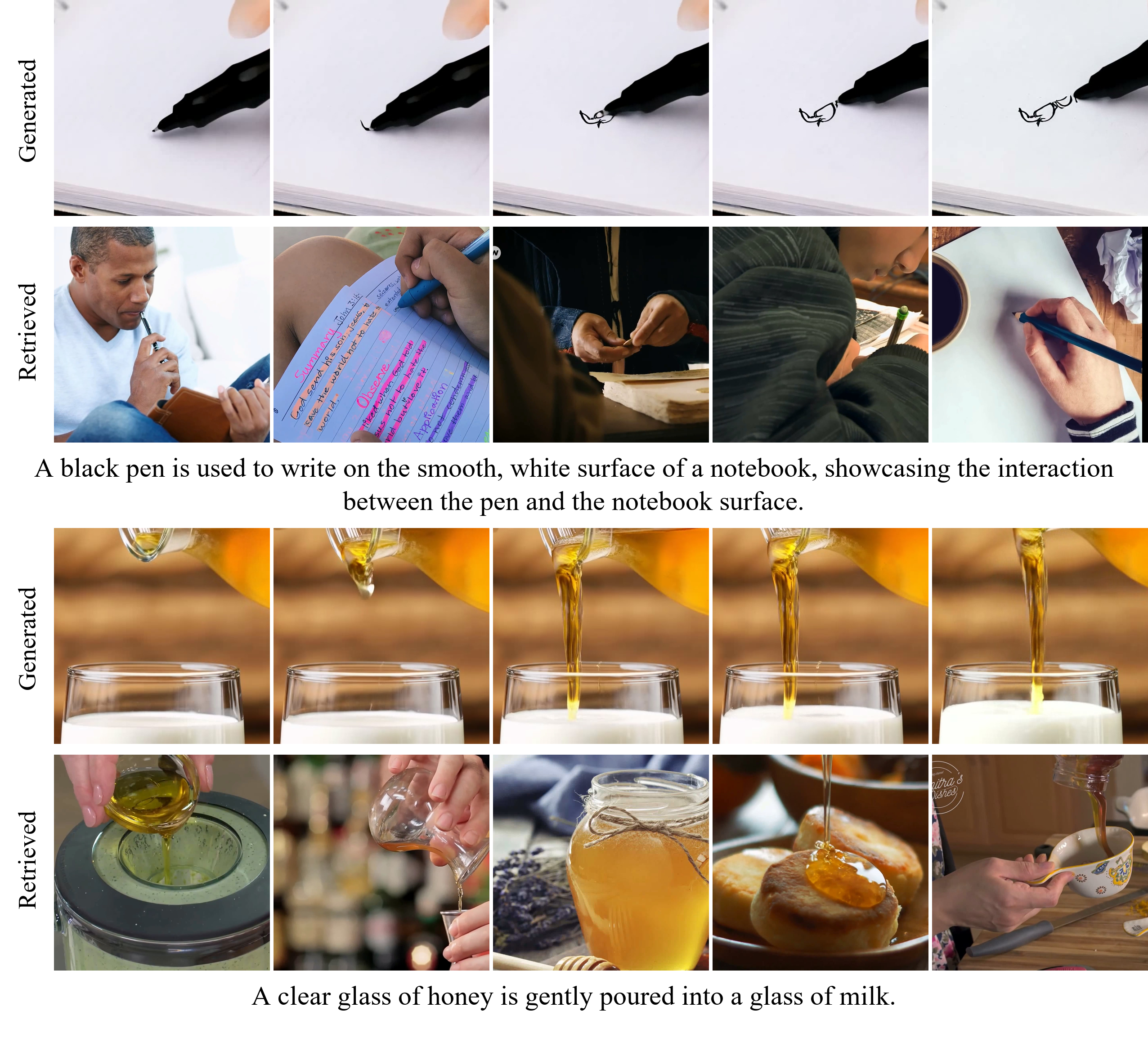}
  \caption{For each prompt, the top row shows sampled frames from the generated video. The bottom row shows the five highest-ranked retrieval candidates. The main experiments use the top three candidates ($K{=}3$) for generation.}
  \label{fig:app-retrieval-examples}
\end{figure*}

\clearpage

\section{Additional Experimental Details}
\label{app:additional-exp}

\subsection{Benchmark Protocol Details}

PhyGenBench~\citep{meng2024phygenbench} contains $160$ prompts designed to evaluate fine-grained physical laws in text-to-video generation. The prompts are commonly grouped into four domains: \emph{Mechanics}, \emph{Optics}, \emph{Thermal}, and \emph{Material Properties}. Our implementation assigns each stage a score in $[0,3]$. Stage~1 assesses physical plausibility in individual frames. Stage~2 evaluates temporal order using the first frame, a frame selected according to the retrieval instruction, and the last frame. Stage~3 assesses physical correctness across frames sampled throughout the video. We report benchmark scores on a normalized $[0,1]$ scale and subcategory changes on the original 0--3 scale.

VideoPhy2~\citep{bansal2025videophy2} provides a complementary evaluation focused on action-centric physical commonsense and semantic adherence. Its official protocol reports semantic adherence (SA), physical commonsense (PC), and Joint Score, defined as the percentage of samples satisfying both $\mathrm{SA}\geq 4$ and $\mathrm{PC}\geq 4$. We report VideoPhy2-AutoEval results on a fixed balanced 120-prompt subset sampled from the official VideoPhy2 test set, balancing hard/non-hard prompts and activity/interaction categories where possible. We use the benchmark's upsampled captions for generation and evaluation. The subset is fixed using a saved random seed and archived prompt IDs to ensure reproducibility across model variants.

\subsection{Representative Benchmark Prompts}

Table~\ref{tab:benchmark-prompts} gives representative prompts from the two evaluation benchmarks. PhyGenBench prompts specify a physical scenario and expected physical law, while VideoPhy2 prompts describe dynamic actions or interactions that are judged for both semantic adherence and physical commonsense.

\begin{table*}[htbp]
  \caption{Representative prompts and physical phenomena in PhyGenBench and VideoPhy2.}
  \label{tab:benchmark-prompts}
  \centering
  \small
  \setlength{\tabcolsep}{4pt}
  \begin{tabular}{p{0.13\textwidth}p{0.46\textwidth}p{0.20\textwidth}>{\raggedright\arraybackslash}p{0.12\textwidth}}
    \toprule
    Benchmark & Prompt example & Physical focus & Evaluation focus \\
    \midrule
    PhyGenBench & A cup of water is slowly poured out in the space station, releasing the liquid into the surrounding area. & Gravity / lack of gravity & Stated law compliance \\
    PhyGenBench & A clear plastic straw is slowly inserted into a glass of crystal-clear water, revealing the visual changes as the straw interacts with the liquid. & Refraction & Stated law compliance \\
    PhyGenBench & A timelapse captures the reaction as concentrated sulfuric acid is poured onto a piece of bread. & Dehydration property & Stated law compliance \\
    VideoPhy2 & A golfer addresses the ball, takes a backswing, and hits the ball, sending it arcing high into the air. & Gravity; conservation of mass & SA and PC \\
    VideoPhy2 & Multiple balls are grouped near a pocket; a precise shot pockets two of the balls. & Hardness / contact dynamics & SA and PC \\
    VideoPhy2 & A person flips their hair over and uses a hairdryer to lift the roots, giving their hair more volume. & Fluid dynamics & SA and PC \\
    \bottomrule
  \end{tabular}
\end{table*}

\subsection{PhyGenBench Evaluation Backend}

We use Kimi K2.6 with the PhyGenEval prompt structure to score all reproduced PhyGenBench videos. We keep the evaluator, parsing logic, and score normalization fixed across the \wanbase{} and \wanours{} runs and all PhyGenBench ablations. Each comparison uses identical prompts across variants.

\subsection{PhyGenBench Subcategory Analysis}
\label{app:subcategory-analysis}

Figure~\ref{fig:all-subcategories} reports the full PhyGenBench subcategory-level changes between \wanours{} and the native \wanbase{} baseline. This figure complements the main-text summary in Figure~\ref{fig:subcategory-extremes}.

\begin{figure}[htbp]
  \centering
  \includegraphics[width=0.90\linewidth,height=0.78\textheight,keepaspectratio]{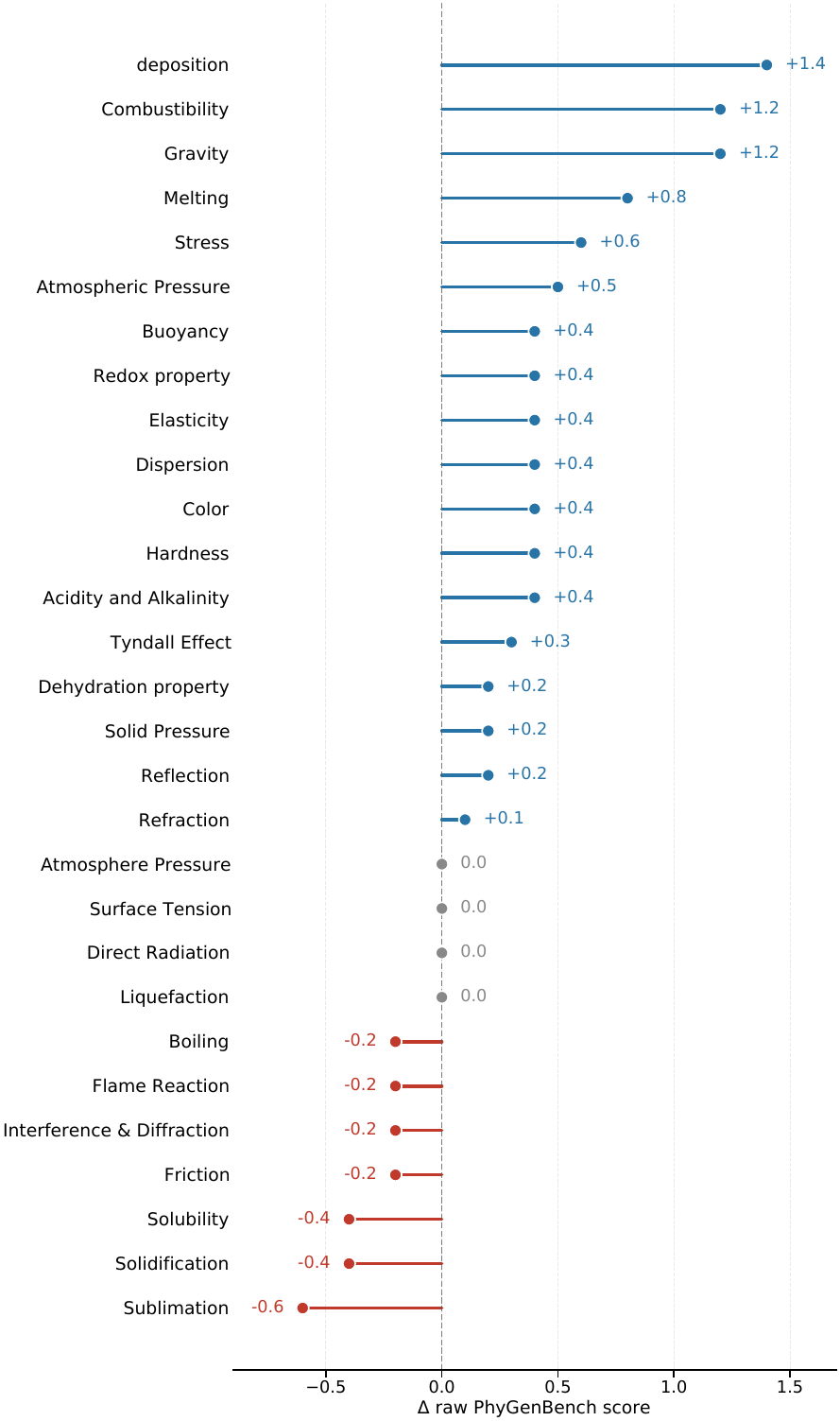}
  \caption{PhyGenBench score changes by subcategory for \wanours{} relative to native \wanbase{}, in points on the original 0--3 scale. We retain the original PhyGenBench labels ``Atmosphere Pressure'' (3 prompts) and ``Atmospheric Pressure'' (2 prompts) as separate subcategories.}
  \label{fig:all-subcategories}
\end{figure}

\begingroup
\subsection{Human Evaluation of Physical Plausibility}
\label{app:human-four-rater}

We evaluated physical plausibility on a fixed, balanced set of 120
VideoPhy2 prompts (60 hard and 60 non-hard). For each prompt, we paired
one video generated by \wanbase{} with one generated by \wanours{}.
The web interface displayed the prompt and both videos side by side.
Video positions were randomized independently for each rater.
During scoring, raters were blinded to which method generated each video.
Five raters independently scored both videos in each pair, yielding
1,200 video--rater records. They rated each video for physical plausibility
(PC), semantic adherence (SA), and action completion, with an optional
rating of subject-motion intensity.

\noindent\textbf{Scoring rubric.}
PC: 1 = severe physical violations; 2 = clear local violations;
3 = mostly plausible with minor issues; 4 = plausible observed interaction
(N/A if the requested action is absent or unobservable).
SA: 1 = key objects/actions missing; 2 = multiple key requirements missing;
3 = mostly aligned with the prompt; 4 = all key requirements satisfied.
Action completion: 0 = the requested action does not occur;
1 = partially unfolds; 2 = sufficiently unfolds.
Optional subject motion: 1 = nearly static; 2 = slight; 3 = moderate;
4 = strong. Motion measures subject-motion intensity rather than quality;
camera motion, flicker, and noise are excluded.

For each metric, we averaged valid paired ratings within each prompt
and computed the between-method differences. We report 95\% confidence
intervals from a paired bootstrap over prompts. W/T/L counts compare
the rater-averaged scores for each prompt. Motion has complete
paired data from all five raters for 112 prompts, four raters for seven,
and two raters for one prompt; missing ratings are not filled with zeros.

Table~\ref{tab:human-four-rater} in Section~\ref{subsec:human-eval}
reports the paired results for all prompts and the PC breakdown by difficulty.
PC ratings have a mean pairwise
quadratic-weighted Cohen's $\kappa$ of 0.708.

\noindent\textbf{Qualitative observations.}
Table~\ref{tab:human-qualitative} summarizes examples from optional
rater comments on contact, fluid motion, collision sequences, and
remaining failures.

\begin{table}[htbp]
  \centering
  \footnotesize
  \setlength{\tabcolsep}{3pt}
  \caption{Illustrative qualitative observations from optional
  rater comments.}
  \label{tab:human-qualitative}
  \begin{tabular}{@{}p{0.17\linewidth}p{0.27\linewidth}p{0.48\linewidth}@{}}
    \toprule
    Aspect & Example & Rater's observation \\
    \midrule
    Contact & Crane lifting bricks & \wanours{} shows securing straps; \wanbase{} lifts the load without visible contact. \\
    Contact & Child pushing a toy car & \wanours{} shows a push before movement; the car moves without contact in \wanbase{}. \\
    Fluid motion & Jet-ski race & Water wakes and splashes appear more natural in \wanours{}. \\
    Collision sequence & Bicycle hitting a snowbank & \wanours{} shows a more coherent progression toward impact. \\
    Remaining failures & Pizza toss; scissors & \wanours{} still shows abnormal pizza motion and, in another clip, deformed scissors. \\
    \bottomrule
  \end{tabular}
\end{table}

\begin{figure}[htbp]
  \centering
  \includegraphics[width=\linewidth]{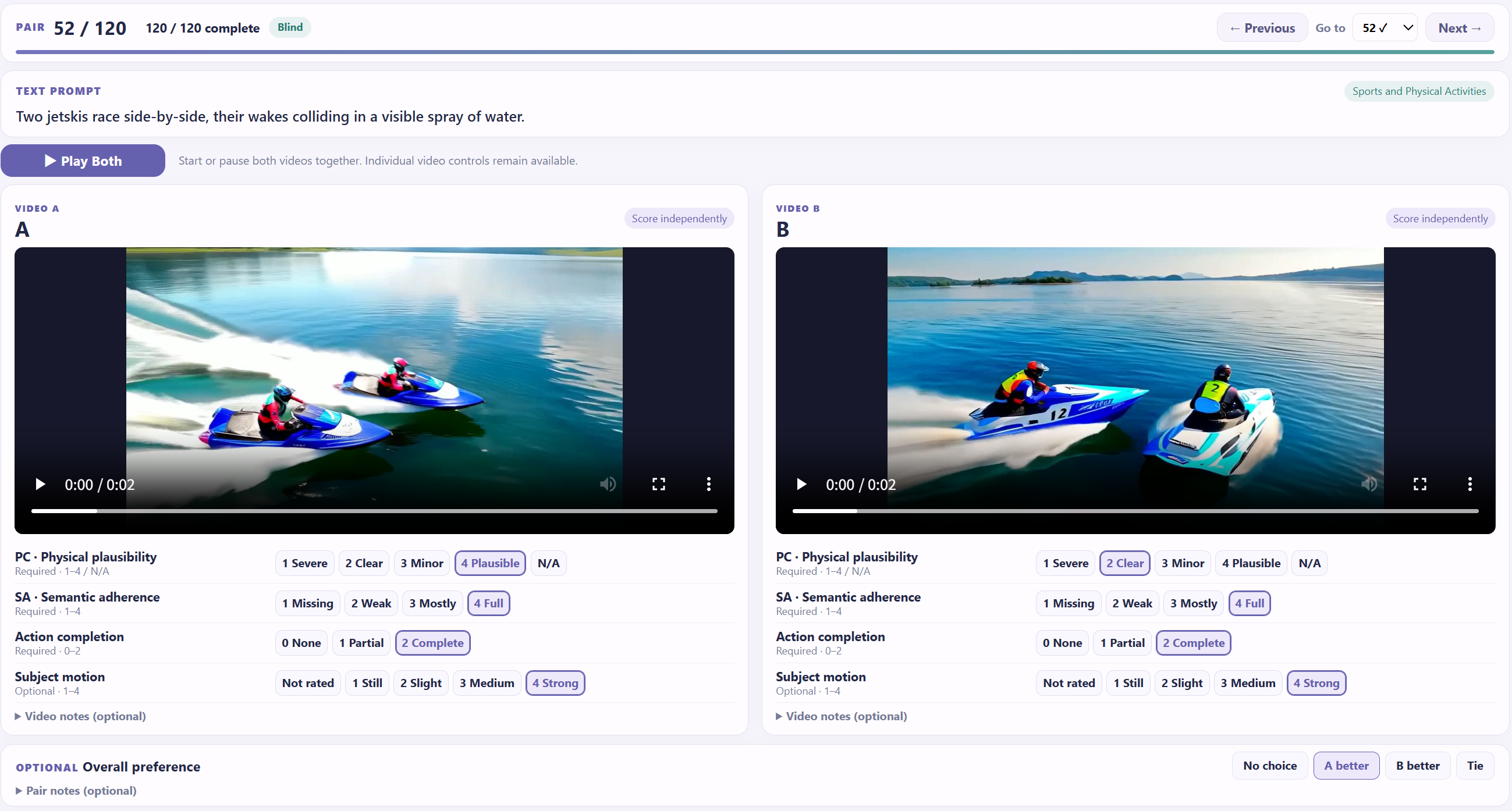}
  \caption{Web interface for the blinded VideoPhy2 evaluation.
  Raters could play the paired videos in sync and score each video
  separately for PC, SA, and action completion. They could also rate
  subject-motion intensity.}
  \label{fig:human-four-rater-interface}
\end{figure}
\endgroup

\section{Additional Implementation Details}
\label{app:impl}

\subsection{Retrieval Bank and Training Data}

We build the retrieval bank and training targets from OpenVidHD, the high-resolution subset of OpenVid-1M~\citep{nan2024openvid}. Our retrieval bank is defined as the full non-static subset of OpenVidHD and contains $115{,}705$ videos. We further construct a fixed target set of $1{,}000$ videos, split into $800$ training, $100$ validation, and $100$ test targets. Captions for the retrieval bank are taken from the corresponding OpenVidHD metadata. We embed both target prompts and retrieval-bank captions using \href{https://huggingface.co/Alibaba-NLP/gte-base-en-v1.5}{\texttt{Alibaba-NLP/gte-base-en-v1.5}}~\citep{li2023gte}, $\ell_2$-normalize the embeddings, and perform nearest-neighbor search with a FAISS \texttt{IndexFlatIP} index~\citep{douze2024faiss}. For each target prompt, the top-5 retrieved references are precomputed once and reused across training, evaluation, and ablations. This fixed retrieval cache ensures that retrieval-budget comparisons vary only the number of active references: the $K=1,\ldots,5$ settings activate prefixes of the same saved top-5 list. Similarly, the shuffled-reference ablation preserves the cached reference lists but permutes their assignment to prompts, isolating the effect of reference relevance without changing memory length or retrieval format.

\noindent\textbf{Target--reference separation.}
Each target query excludes its own video ID before selecting references. The saved lists contain zero self-ID matches across all 1,000 targets, including the 792 effective training targets. The exclusion is ID-based; other clips from the same source video may remain. Final evaluation uses external PhyGenBench and VideoPhy2 prompts; benchmark videos and evaluation labels are not generator inputs.

\subsection{Training Hyperparameters}
\label{app:training-hparams}

Table~\ref{tab:training-hparams} summarizes the training hyperparameters for the \phymem{} checkpoint used in the main results. Training uses the fixed $800$-video training split described above; after filtering unavailable target latents, $792$ training videos remain. We train only the memory module while keeping the Wan2.1 backbone, text encoder, and Wan VAE frozen.

\begin{table}[htbp]
  \caption{Training hyperparameters for the main \phymem{} checkpoint.}
  \label{tab:training-hparams}
  \centering
  \small
  \begin{tabular}{ll}
    \toprule
    Item & Value \\
    \midrule
    Trainable parameters & $\approx 33.9$M \\
    Base generator / text encoder / Wan VAE & Frozen \\
    Optimizer & AdamW \\
    Learning rate & $1\times10^{-4}$ \\
    Batch size & $4$ \\
    Hardware & $3$ H100 GPUs \\
    Approximate training time to main checkpoint & Within one day of active training \\
    \bottomrule
  \end{tabular}
\end{table}

\subsection{Generation Settings}
\label{app:generation-settings}

Table~\ref{tab:generation-settings} reports the generation settings used for the controlled main results unless otherwise specified. The \wanbase{} baseline uses the native no-reference Wan2.1 generation path with the same prompts, seeds, video length, resolution, sampler, and guidance scale. \wanours{} uses the same frozen Wan2.1 backbone and the same sampling settings, with retrieved memories enabled through the selected \phymem{} checkpoint described in Appendix~\ref{app:training-hparams}. We do not use Wan prompt expansion; PhyGenBench uses the benchmark prompts, while VideoPhy2 uses the benchmark-provided upsampled captions.

\begin{table}[htbp]
  \caption{Generation settings for the controlled main experiments.}
  \label{tab:generation-settings}
  \centering
  \small
  \begin{tabular}{ll}
    \toprule
    Item & Value \\
    \midrule
    Base model & Wan2.1-T2V-1.3B \\
    Retrieval budget & Top-$3$ references \\
    Resolution & $832\times480$ \\
    Generated frames & $33$ \\
    Output fps & $15$ \\
    Sampling steps & $40$ \\
    Guidance scale & $5.0$ \\
    Random seed & $42$ \\
    Prompt expansion & Disabled \\
    \bottomrule
  \end{tabular}
\end{table}

\begingroup
\subsection{Compute and Runtime Measurements}
\label{app:compute-budget}

\noindent\textbf{Training resources.}
The interface has 33.9M trainable parameters; the pretrained models remain
frozen. A reproduction run used 792 training videos, global batch size 4,
three H100 GPUs with three-way sequence parallelism, activation
checkpointing, and 21 latent frames per target. Updates 41--200 averaged
42.445\,s per update, with GPU-memory spot measurements of approximately
40\,GiB per device. 

\noindent\textbf{Inference protocol.}
We measured five fixed VideoPhy2 prompts on one A100 PCIe 40\,GB.
All paths use the generation settings in Appendix~\ref{app:generation-settings},
with identical sampling and model-offloading settings.
Each path ran in a separate process, with one warm-up excluded and
CUDA-synchronized timings. Table~\ref{tab:inference-cost} summarizes
both the online operations and their measured costs.

\begin{table}[htbp]
  \centering
  \small
  \setlength{\tabcolsep}{4pt}
  \caption{Inference paths and cost on one A100 across five prompts.
  Time is per request, reported as mean $\pm$ sample standard deviation.
  Memory is the maximum PyTorch peak allocated memory across the five
  runs. Model loading, MP4 export, and offline reference encoding are
  excluded.}
  \label{tab:inference-cost}
  \begin{tabular}{@{}>{\raggedright\arraybackslash}p{0.25\linewidth}>{\raggedright\arraybackslash}p{0.35\linewidth}rr@{}}
    \toprule
    Method / cache & Online operations & Time (s) & Peak (GiB) \\
    \midrule
    \wanbase{} & Generate without reference memory & $60.796\pm0.106$ & 11.305 \\
    \wanours{}, adapted memory & Load adapted memory; generate & $86.529\pm0.050$ & 11.317 \\
    \wanours{}, reference tokens & Retrieve; load tokens; adapt; generate & $86.665\pm0.059$ & 11.962 \\
    \bottomrule
  \end{tabular}
\end{table}

Reference-token caches store frozen V-JEPA2 features that can be reused
across prompts. Adapted-memory caches additionally apply the trained
adapter to a fixed reference list. Both cache-hit paths avoid online
V-JEPA2 encoding. The reference-token path increases request time by
approximately 42.6\% over \wanbase{}.

\noindent\textbf{Offline reference preparation.}
With V-JEPA2 loaded and warmed up, encoding the 15 reference clips took
$2.011\pm0.249$\,s per clip, including decoding, preprocessing, encoder
forward, and pooled-feature transfer to CPU. This stage excludes model
loading and cache-file writing, and can be performed once per reference
video before generation.

\begin{table}[htbp]
  \centering
  \small
  \setlength{\tabcolsep}{6pt}
  \caption{Storage footprint of reference memory, using decimal units.
  The full token-cache size is extrapolated from the measured cache
  in the same float32 format.}
  \label{tab:storage-cost}
  \begin{tabular}{@{}lrl@{}}
    \toprule
    Storage item & Size & Basis \\
    \midrule
    Retrieval index and metadata & 466\,MB & Measured \\
    Reference-token cache (5,695 clips) & 6.42\,GB & Measured \\
    Full token cache (115,705 clips) & 130.5\,GB & Estimated \\
    Raw retrieval videos (115,705 clips) & 1.68\,TB & Measured \\
    \bottomrule
  \end{tabular}
\end{table}

\endgroup

\subsection{Reference-Relevance and Budget Diagnostic Protocol}
\label{app:retrieval-diagnostic-protocol}

The reference-relevance and retrieval-budget ablations are evaluated on the same fixed 80-prompt PhyGenBench diagnostic subset used by the other mechanism rows in Table~\ref{tab:mechanism-ablation}. Prompts, generation settings, evaluator backend, and parsing logic are held fixed across all rows. For each prompt, we retrieve and cache a ranked top-5 reference list once. The $K=1,\ldots,5$ variants activate prefixes of this saved list, and the $K=0$ row disables reference memory while preserving the native no-reference generation path. Consequently, the retrieval-budget sweep changes only the number of active reference memories, without changing the retrieval backend or ranking order.

For the shuffled-reference condition, we keep $K$ fixed and preserve the memory tensor shape, token count, reference preprocessing, and injection pathway. We then randomly permute the prompt-to-reference-list assignment within the diagnostic set after retrieval. This preserves the marginal distribution of reference videos and the amount of injected memory, while breaking semantic alignment between each prompt and its references. The comparison therefore tests whether prompt-aligned retrieved context is important beyond the capacity increase from additional key/value memory.

\subsection{Memory-Module Configuration}
\label{app:memory-config}

\begin{table}[htbp]
  \caption{Memory-module configuration for Wan2.1. For the interface described in Section~\ref{sec:method}, we report the V-JEPA2 token dimension, compressed memory grid, Wan hidden dimension, maximum number of references, and trainable parameter count.}
  \label{tab:memory-config}
  \setlength{\tabcolsep}{5pt}
  \centering
  \begin{tabular}{ll}
    \toprule
    Quantity / component & Default value \\
    \midrule
    V-JEPA2 token dimension $d_J$ & $1408$ \\
    Compressed memory grid & $8\times5\times5$ \\
    Tokens per reference $N_m$ & $200$ \\
    Wan hidden dimension $d_W$ & $1536$ \\
    Memory-module self-attention blocks $L_A$ & $2$ \\
    Maximum references $K$ & $5$ \\
    Global memory scale $\alpha$ & initialized to $0.2$ \\
    Training $g_i$ & Rank-aware dropout and soft gating (Appendix~\ref{app:masks-gates}) \\
    Inference $g_i$ & $1$ for valid references \\
    Trainable parameters & $\approx 33.9$M \\
    \bottomrule
  \end{tabular}
\end{table}

\subsection{Wan VAE Memory Baseline}
\label{app:vae-memory-baseline}

The Wan VAE memory ablation compares two representation sources within the reference-memory interface. This baseline is a generator-native VAE latent construction: we replace V-JEPA2 reference tokens with latents encoded by the native Wan VAE encoder. For each retrieved reference video, we use the same Wan VAE encoder that defines the Wan generator latent space and encode the reference into a latent tensor with channel dimension $16$ and shape $[16,21,60,104]$ after temporal normalization. To match the V-JEPA2 memory budget, we apply 3D adaptive average pooling to a fixed $8\times5\times5$ grid, flatten the result into $200$ tokens, and project each $16$-dimensional VAE token to the memory-module input width using a lightweight stem:
\begin{equation}
  [16,21,60,104]
  \to [16,8,5,5]
  \to [200,16]
  \xrightarrow{\mathrm{LayerNorm}+\mathrm{Linear}}
  [200,1408].
\end{equation}
After the source-specific input projection, both variants use the same retrieval slots, masking convention, memory-module architecture, and self-attention interface. The ablation compares Wan VAE and V-JEPA2 features within this shared interface. Differences in encoder architecture, pretraining, and input projection prevent attributing the gain solely to the predictive objective.

\subsection{Caching and Missing-Token Handling}

We cache target Wan VAE latents and pooled V-JEPA2 reference tokens. Missing training-reference slots are zero-filled and marked invalid before stochastic reference dropout. The live inference path can encode missing reference features on demand.

\subsection{Masks, Gates, and Wrapper Behavior}
\label{app:masks-gates}

Reference validity is represented by a token-level attention mask. We start from a reference-existence mask in $\{0,1\}^{B\times K}$ and expand each valid reference across its $200$ memory tokens, producing a token-level mask in $\{0,1\}^{B\times(K\cdot200)}$. The memory sequence itself always follows a fixed $K\cdot200$ slot layout. Wan's native spatiotemporal rotary positional encoding, based on RoPE~\citep{su2021roformer}, is applied only to the main video tokens; retrieved reference tokens remain in the memory-module feature space and are used only as external key/value memory.

During training, we retain the highest-ranked reference whenever its cache is available. We independently drop each lower-ranked reference with probability $0.3$ and sample gates for the remaining lower-ranked references uniformly from $[0.7,1.0)$. Zeroing dropped slots at fixed key/value positions keeps tensor shapes constant during distributed training. At inference, a token-level attention mask excludes invalid references, and all valid references have unit gates.

\begin{table}[htbp]
  \caption{Training-time and inference-time behavior of the full implementation. The table highlights the implementation differences introduced by reference regularization, distributed training, and inference-time masking.}
  \label{tab:train-infer}
  \centering
  \small
  \begin{tabular}{lll}
    \toprule
    Aspect & Training & Inference \\
    \midrule
    Wan backbone & Frozen with activation checkpointing & Frozen, eval mode \\
    Reference mask & Slotwise dropout; zeroed slots & Valid refs only; strict token mask \\
    Soft gates & Rank-aware random gates & All valid gates set to $1$ \\
    Memory-module mode & Train mode, $\alpha$ learnable & Eval mode, $\alpha$ fixed \\
    Injection wrapper & Dedicated training wrapper & Patched Wan blocks \\
    \bottomrule
  \end{tabular}
\end{table}

\clearpage
\begingroup
\section{Wan2.2 Evaluation and Comparisons with VideoREPA and PhyGDPO}
\label{app:wan22-comparison}

\paragraph{Extending PhyMem to Wan2.2.}
We train the memory interface to project V-JEPA2 reference tokens into the
hidden space of Wan2.2-TI2V-5B, keeping the encoder and generator frozen.
We evaluate Wan2.2 with and without \phymem{} on all 160 PhyGenBench
prompts. We evaluate VideoREPA~\citep{zhang2025videorepa} and
PhyGDPO~\citep{cai2026phygdpo} on the same prompts using their respective
backbones.

\paragraph{Experimental protocol.}
Each system generates one 33-frame video per prompt at
$832\times480$ and 15 fps, using seed 42, 40 sampling steps, and a
guidance scale of 5.
For VideoREPA, we load the authors' released LoRA weights on CogVideoX-5B
and use DPM sampling with LoRA scale 0.5 (dynamic guidance disabled).
For PhyGDPO, we load the authors' released LoRA weights on Wan2.1-T2V-1.3B.
PhyGDPO and the two Wan2.2 systems use UniPC (shift 5).
\phymem{} uses three references per prompt.
We score all 640 videos with the same official Kimi API backend
(\texttt{kimi-k2.6}), using a common
PhyGenEval prompt structure, frame-selection policy, and parsing logic.

\begin{table}[htbp]
  \centering
  \small
  \setlength{\tabcolsep}{4pt}
  \caption{PhyGenBench scores by domain across 160 prompts. Each domain
  score averages the normalized scores for prompts in that domain. Cat.\ Macro is the
  unweighted mean of the four domain scores. All scores range from 0 to 1
  (higher is better).}
  \label{tab:wan22-official-domains}
  \begin{tabular}{lccccc}
    \toprule
    Method & Mechanics & Optics & Thermal & Material & Cat.\ Macro \\
    \midrule
    Wan2.2 & 0.383 & 0.587 & 0.200 & \textbf{0.325} & 0.374 \\
    Wan2.2 + \phymem{} & \textbf{0.425} & \textbf{0.600} & \textbf{0.300} & 0.292 & \textbf{0.404} \\
    VideoREPA & 0.292 & 0.433 & 0.244 & 0.283 & 0.313 \\
    PhyGDPO & 0.342 & 0.547 & 0.156 & 0.250 & 0.323 \\
    \bottomrule
  \end{tabular}
\end{table}

\begin{table}[htbp]
  \centering
  \small
  \setlength{\tabcolsep}{6pt}
  \caption{PhyGenBench scores by evaluation stage on the same 160 prompts.
  Stage 1 assesses single frames, Stage 2 assesses temporal relationships
  across frames, and Stage 3 assesses the sampled video sequence.
  Final uses the same per-prompt aggregation as Table~\ref{tab:wan22-paired}.}
  \label{tab:wan22-official-stages}
  \begin{tabular}{lcccc}
    \toprule
    Method & Stage 1 & Stage 2 & Stage 3 & Final \\
    \midrule
    Wan2.2 & 0.485 & 0.327 & 0.442 & 0.398 \\
    Wan2.2 + \phymem{} & \textbf{0.496} & \textbf{0.344} & \textbf{0.463} & \textbf{0.423} \\
    VideoREPA & 0.408 & 0.227 & 0.448 & 0.325 \\
    PhyGDPO & 0.435 & 0.256 & 0.419 & 0.348 \\
    \bottomrule
  \end{tabular}
\end{table}

\paragraph{Results.}
Tables~\ref{tab:wan22-official-domains}
and~\ref{tab:wan22-official-stages} show that \phymem{} improves the
Wan2.2 Final score from 0.398 to 0.423 and the domain macro average
from 0.374 to 0.404. Scores improve across all three evaluation stages
and in three of the four physical domains. Comparisons with VideoREPA
and PhyGDPO provide additional context, as these systems use different
backbones and training procedures.

\paragraph{Qualitative comparisons.}
Figures~\ref{fig:wan22-chalk-cloth} and~\ref{fig:wan22-pin-ball} compare four
PhyGenBench prompts. Within each example, columns align the four videos
by timestamp. From top to bottom, the rows show PhyGDPO, VideoREPA,
native Wan2.2, and Wan2.2 + \phymem{}.

\begin{figure}[htbp]
  \centering
  \includegraphics[width=\linewidth]{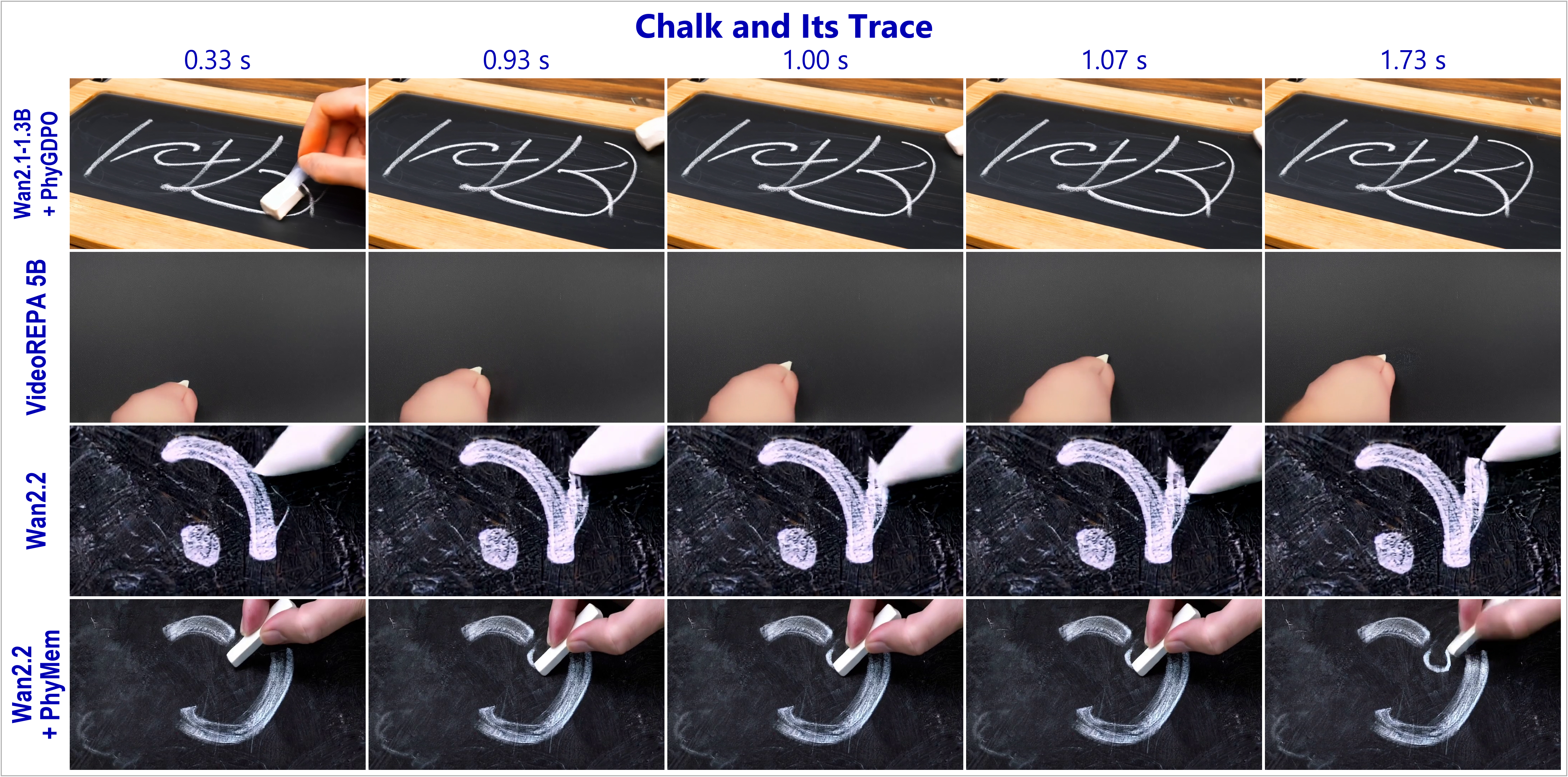}\par\smallskip
  \includegraphics[width=\linewidth]{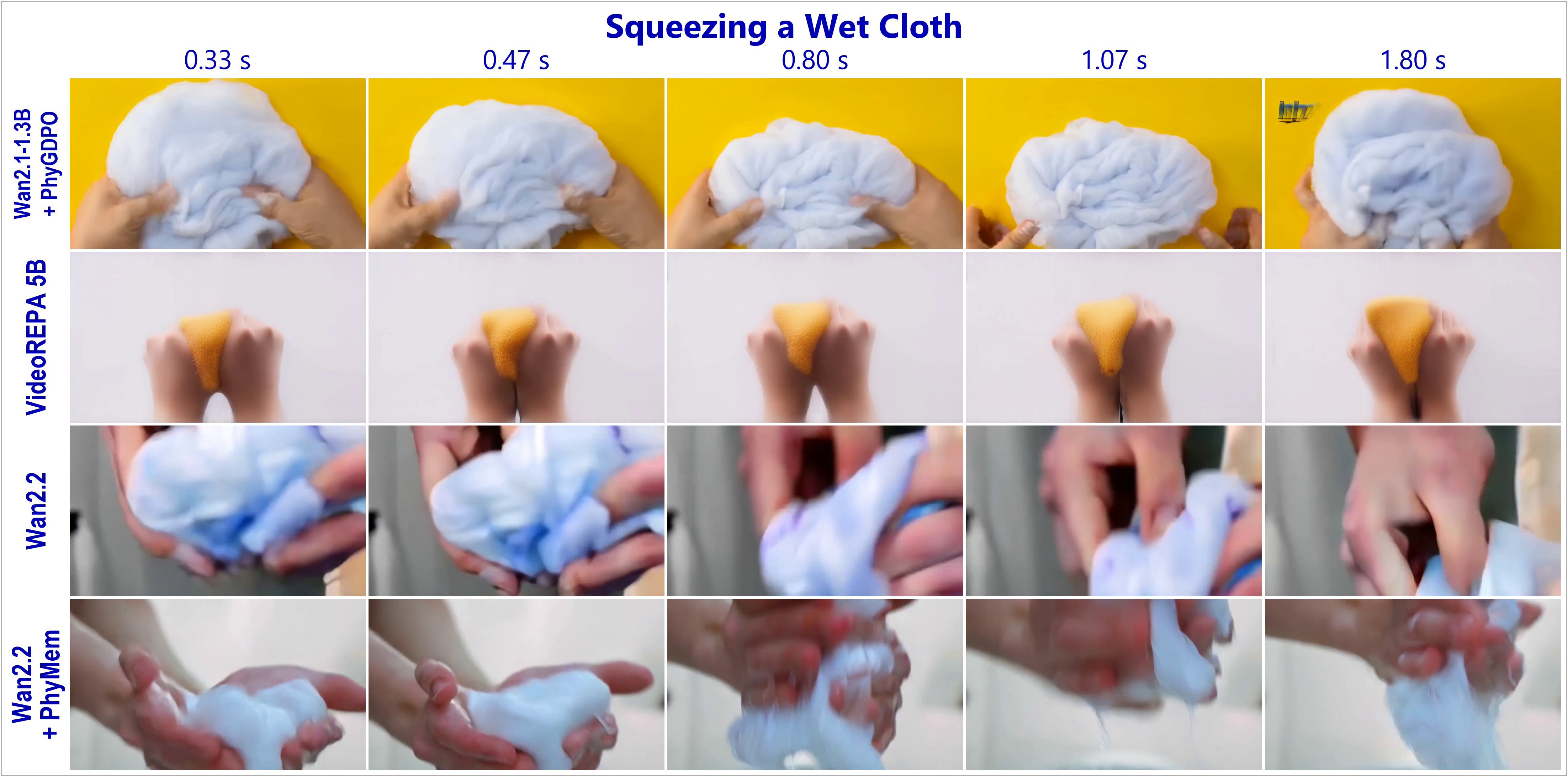}
  \caption{\textbf{Chalk writing and squeezing a wet cloth.}
  With \phymem{}, a curved chalk mark grows along the moving tip's path.
  In native Wan2.2, a short upright stroke suddenly appears above the tip
  as the chalk moves down and to the right (0.93--1.07\,s). In PhyGDPO,
  strokes extend away from the moving tip. In VideoREPA, the writing motion
  leaves little visible trace. In the cloth example,
  thin streams of water fall below the compressed fabric with \phymem{}.
  Little water drains from the cloth in native Wan2.2. In VideoREPA the
  hands clasp a compact yellow object that barely changes shape. In
  PhyGDPO, the hands squeeze the cloth without any visible outflow.}
  \label{fig:wan22-chalk-cloth}
\end{figure}

\begin{figure}[htbp]
  \centering
  \includegraphics[width=\linewidth]{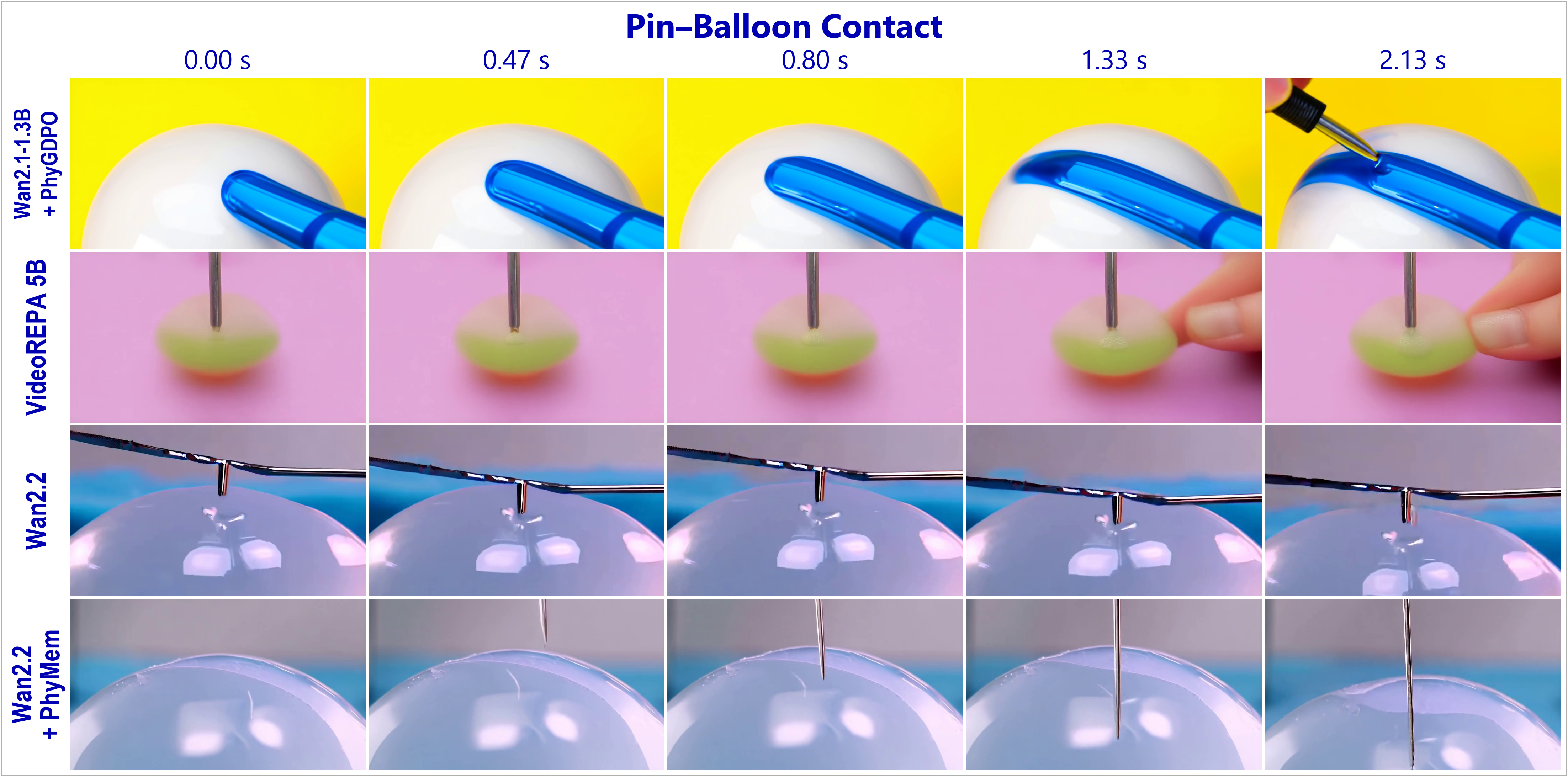}\par\smallskip
  \includegraphics[width=\linewidth]{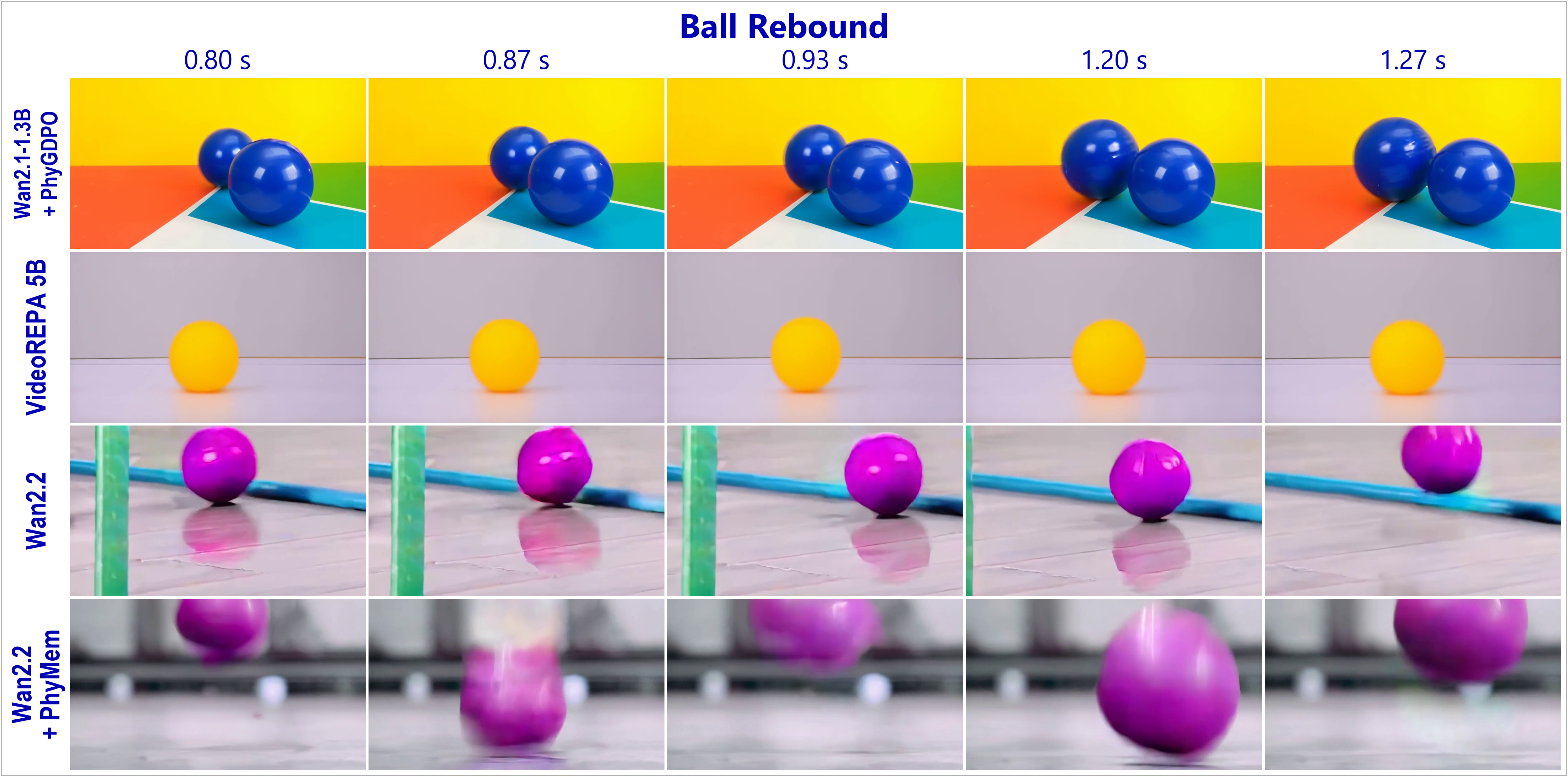}
  \caption{\textbf{A pin pressing into a water-filled balloon and a rubber
  ball rebounding.} With \phymem{}, the balloon's upper contour
  deforms where the pin presses. In native Wan2.2, a blunt peg on a
  horizontal bar never visibly touches the balloon. VideoREPA shows a thick rod against
  a small object with little visible deformation. With PhyGDPO, a thick,
  blunt object touches the balloon without a visible indentation. A blue
  shape spreads sideways across the surface. The native Wan2.2 ball
  slides sideways close to the floor before rising abruptly.
  With \phymem{}, three consecutive frames (0.80--0.93\,s) show the ball
  descending to the floor and rebounding. The VideoREPA ball moves along
  the floor with little visible bounce. In PhyGDPO, two blue balls roll
  close to the floor with little visible rebound.}
  \label{fig:wan22-pin-ball}
\end{figure}

\clearpage
\endgroup

\begingroup
\section{Human Evaluation of Reference Dynamics}
\label{app:reference-dynamics-human}

\paragraph{Reference conditions.}
We prepared 40 prompts describing interactions for which semantically
similar reference videos can exhibit different dynamics. For each prompt,
we construct three conditions, each containing three reference videos
($K=3$). A and B are manually selected from online video sources:
\textbf{A} depicts the target interaction with compatible dynamics;
\textbf{B} shares similar objects or scene context but depicts a different
interaction or motion pattern. \textbf{C} contains three repeated-frame
clips derived one-to-one from A, using a fixed frame from each source
clip. All references pass through the same frozen V-JEPA2 encoder and
memory interface.

\noindent\textbf{Examples of A/B reference differences.}
\begin{itemize}
  \item \textbf{Billiard-ball collision:} A shows ball-to-ball contact
  followed by motion of the struck ball; B shows billiards-related ball
  motion or cue play without the target ball-to-ball collision.
  \item \textbf{Ball rebound:} A shows a ball falling, contacting a
  surface, and rebounding; B shows ball rolling or handling without
  the target drop-and-rebound sequence.
  \item \textbf{Grain pouring:} A shows dry grains or rice falling from
  a tilted container into a receiving container; B shows stirring or
  turning rice within a container, sharing the rice/container context
  but a different interaction.
\end{itemize}

\paragraph{Generation and human evaluation.}
All 120 outputs use the same Wan2.1-T2V-1.3B + \phymem{} model and
the generation settings in Appendix~\ref{app:generation-settings}.
Five raters each score all outputs, yielding 600 video--rater records.
The interface displays the prompt, a shared target-interaction criterion,
and the three generated videos. Prompt order and video positions are
randomized for each rater; reference clips and condition labels are
hidden. Each video is scored separately, and ties are allowed.

\paragraph{Scoring and analysis.}
PC, SA, and subject motion use the 1--4 scales described in
Appendix~\ref{app:human-four-rater}. Target-interaction completion is
scored as 0 (absent), 1 (partial), or 2 (fully shown), according to the
prompt-specific criterion. All 600 records have scores for all four
measures. The means and paired PC differences are reported in
Section~\ref{subsec:human-eval}.
The main PC comparisons are A--B and A--C; their 95\% bootstrap
intervals resample prompts and raters while preserving paired conditions.
W/T/L compares each prompt's scores after averaging the five raters.
PC ratings have a mean pairwise quadratic-weighted Cohen's $\kappa$
of 0.582.

\endgroup

\end{document}